\documentclass[letterpaper]{article}

\newif\ifarxiv
\arxivtrue

\ifarxiv
    \usepackage[preprint]{aaai2027}
\else
    \usepackage[ccby]{aaai2027}
\fi
\usepackage[hyphens]{url}
\usepackage{graphicx}
\usepackage{natbib}
\usepackage{caption}
\usepackage{booktabs}
\usepackage{microtype}
\usepackage{amsmath,amssymb,amsthm,mathtools}
\usepackage{tikz}
\usetikzlibrary{arrows.meta,positioning}
\ifarxiv
    \usepackage{subcaption}
\fi
\usepackage{thmtools,thm-restate}
\usepackage{cleveref}

\newtheorem{assumption}{Assumption}
\newtheorem{definition}{Definition}
\newtheorem{lemma}{Lemma}
\newtheorem{corollary}{Corollary}
\newtheorem{example}{Example}
\newtheorem{problem}{Problem}

\newcommand{\argmin}{\operatorname*{arg\,min}}
\newcommand{\supp}{\operatorname{supp}}

\newcommand{\indi}{\mathbb{I}}
\newcommand{\distr}{\Delta}
\newcommand{\NN}{\mathbb{N}}
\newcommand{\RN}{\mathbb{R}}
\newcommand{\Prob}{\mathbb P}

\newcommand{\mdp}{\mathcal{M}}
\newcommand{\aX}{\mathcal{X}}
\newcommand{\aS}{\mathcal{S}}
\newcommand{\aA}{\mathcal{A}}
\newcommand{\aG}{\mathcal{G}}
\newcommand{\sinit}{s_0}
\newcommand{\trm}{P}
\newcommand{\pol}{\pi}

\newcommand{\ssh}{\mathfrak{S}}
\newcommand{\sse}{\sigma}
\newcommand{\emss}{\mathcal{E}}
\newcommand{\emod}{\rho}
\newcommand{\eweight}{w}
\newcommand{\good}{\aG}
\newcommand{\safe}{\infty}
\newcommand{\unsafe}{\mathrm{unsafe}}

\newcommand{\inter}{\mathfrak{C}}
\newcommand{\dist}{d}
\newcommand{\TV}{D_{\mathrm{TV}}}
\newcommand{\KL}{D_{\mathrm{KL}}}
\newcommand{\rkl}{\mathrm{rKL}}
\newcommand{\proj}{\Pi}

\title{Expert Modulated Safety Shields}
\author{
    Filip Cano\textsuperscript{\rm 1},
    Thomas A. Henzinger\textsuperscript{\rm 1},
    Konstantin Kueffner\textsuperscript{\rm 2}
    \thanks{Most of the research was conducted while the author was affiliated with the Institute of Science and Technology Austria.}
}
\affiliations{
    \textsuperscript{\rm 1}Institute of Science and Technology Austria\\
    \textsuperscript{\rm 2}University of Oxford\\
    \{filip.cano, tah\}@ist.ac.at,
    konstantin.kueffner@cs.ox.ac.uk
}

\begin{document}

\maketitle

\begin{abstract}
Runtime safety shields enforce formal constraints by blocking potentially unsafe actions. This approach does not differentiate between the remaining admissible actions and may promote unpleasantly hard interventions, motivating the need for softer forms of safety enforcement. We introduce expert modulated safety shields (EMS shields), which reframe shielding as a product of experts. EMS shields are a product-of-experts formulation that separates hard safety from soft behavioural guidance. A safety expert restricts the support of the deployed policy by assigning zero probability to unsafe actions, while a modulating expert re-weights the remaining actions toward preferred behaviour. We show that EMS shields generalise classical safety shields and enable a novel approach for quantifying interference, based on the expected discrepancy between the original and shielded policies. We formulate the problem of synthesizing the least interfering modulator that minimizes interference for a given or learned agent. We present two methods for solving this optimization problem: exact model-based synthesis using value iteration, and a data-driven variant for learning the modulating expert from interaction, with a reinforcement learning setup, for larger problems. In all cases, the shield ensures safety while modulation optimises behaviour within the safe limits.
In our empirical evaluation, EMS shields are shown to significantly reduce overall interference in traces using diverse HighwayEnv environments.
\end{abstract}

\section{Introduction}

Safe reinforcement learning requires mechanisms that prevent unsafe actions at runtime.
A popular approach is to deploy a \emph{safety shield} alongside the
agent~\cite{AlshiekhBEKNT18}. The shield observes the current state, removes
actions disallowed by its safety model, and renormalises the agent's policy
over the remaining actions. This enforces the mask exactly, but
the substantive safety guarantee depends on how the mask was obtained: it may
be almost-sure, probabilistic, finite-horizon, or best-effort. The resulting
intervention is inherently Boolean: an action is either allowed or blocked.

This Boolean view is often too coarse: once the mask is satisfied, it treats all admissible actions as equivalent. A shield that intervenes only when a disallowed action is proposed may appear minimally intrusive at a single decision point, yet cause considerable distortions in the long run.
For instance, accelerating toward a red light may remain admissible if there is enough distance for an emergency brake, but it commits the system to an unnecessarily abrupt correction; gently coasting would respect the same mask while better preserving the agent’s intended behaviour.

We observe that previous shielding mechanisms~\cite{AlshiekhBEKNT18,jansen2020} can be expressed as a product of experts:
the agent policy is one expert, and the other expert is a distribution uniform in its support over the set of admissible actions. This paper goes beyond such uniform distributions and introduces \emph{expert modulated safety shields} (EMS shields), in which one or more policies are included in the product of experts to steer the final shielded policy towards desirable behaviours.
The uniform safety expert determines which actions may be taken; the modulating expert determines how probability mass is distributed among them.
Since the final policy is a product of experts, in states where the agent has a strong preference, that preference can be carried out as long as it is admitted by the mask, and in states where the agent has no strong preferences, the modulating expert can steer the final behaviour towards desired actions.
For example, the modulating expert can implement a safety-inducing regularization, steering the agent towards safer actions, more prominently in states where the preferences of the agent are not very strong.

Apart from including a domain-specific modulating expert, we explore how to synthesise an expert that best adapts to a given agent.
We formalise interference as the expected discrepancy between the
original policy and the shielded policy, measured by some statistical distance between their action distributions at each state.
Considering a fixed agent and safety specification, this leads to a quantitative
synthesis problem: among all modulating experts, find the one that minimises long-run interference between the EMS-shielded policy and the agent.
We study this minimisation problem in two complementary settings: an exact
model-based setting, where the transition model is known, and a data-driven
setting, where the modulating expert is learned from interaction.

In the model-based setting, we assume the agent's policy and the environment's model are known.
We show how to solve the optimization problem using value iteration, where at each iteration we need to solve a minimization problem over all policies satisfying the mask constraint. While this is quite expensive in general, we show that depending on the statistical distance chosen, the minimization problem at each iteration is convex, and for KL divergence, it has a closed form solution.

The data-driven setting addresses cases where the agent's policy, the exact model of the environment, or both are unknown.
In this setting, the modulating expert is represented by a parametrized policy, and the parameters are adjusted at runtime using reinforcement learning. Since the masking expert assigns zero probability to disallowed actions, every induced EMS policy obtained during learning respects the mask by construction. It therefore inherits any guarantee certified for all mask-respecting policies, independently of how it is initialised or trained.

Finally, we compare empirically EMS shields with both classical shielding and a horizon-2 greedy lookahead policy. EMS consistently reduces interference relative to
the classical shield and is on par with the online lookahead policy, while maintaining task performance and using less computational resources.

\section{Classical Safety Shields as a Product of Experts}

\paragraph{Setting.}
We consider an \emph{environment}
$\mdp\coloneqq (\aS , \aA, \trm)$, represented as a Markov decision process (MDP), consisting of a finite state space $\aS$,
a finite action space $\aA$, and a transition function
$\trm\colon \aS \times \aA \to \distr(\aS)$, where $  \distr(\aS) \coloneqq \{p \colon \aS \to [0,1] \mid \sum_{x\in \aS} p(x)=1\}$
is the set of all probability distributions over $\aS$. Within this
environment, there is an \emph{agent} following a \emph{policy}
$\pol \colon \aS \to \distr(\aA)$, mapping each state to a distribution over
actions. The interactions between the agent and the environment generate a
stochastic process $W\coloneqq (S_t,A_t)_{t \in \NN}\sim(\mdp,\pol,\sinit)$, where
$S_0=\sinit$ and, for every $t\geq 0$,
$ A_t \sim \pol(S_t)$, and $
    S_{t+1} \sim \trm(S_t,A_t)$.
We write $\pol(s,a)\coloneqq \pol(s)(a)$ and $\trm(s,a,s')\coloneqq \trm(s,a)(s')$ for $s,s'\in \aS$ and $a\in \aA$. The induced probability measure $\Prob_{\pol,\sinit}$ is standard, and  if the initial state is not important, we drop the subscript and write
$\Prob_{\pol}$. For simplicity, we make the following assumption.

\begin{assumption}
\label{ass:full-support-policy}
The deployed agent's policy $\pol$ has full support, i.e.,
$\supp(\pol(s))=\aA$ for all $s\in\aS$.
\end{assumption}

\paragraph{Safety shielding.}
We take the underlying shield as given. A \emph{safety (pre-)shield} computes
a nonempty action mask $\ssh\colon \aS\to 2^\aA$ from states to permissible
actions. At state $s\in\aS$, the agent is restricted to the actions in
$\ssh(s)$, which induces
the shielded policy
\begin{equation}
\label{eq:classical-shield}
    \pol_\ssh(s,a)
    \coloneqq
    \frac{\indi[a \in \ssh(s)] \pol(s,a)}
    {\sum_{a'\in \aA} \indi[a' \in \ssh(s)]\pol(s,a')}.
\end{equation}
We remark that this is not the only type of shield. A \emph{safety post-shield}
computes a map $\overline{\ssh}\colon \aS\times \aA \to \aA$ from states and actions to a modified permissible action, inducing $\pol_{\overline{\ssh}}(s,a)=\sum_{a'\in \aA}\pol(s,a')\cdot \indi[\overline{\ssh}(s,a')=a]$. Unless otherwise specified we use the term shield equivalently with pre-shields. In any case, classical shields are therefore inherently Boolean: an action is either blocked or left unchanged up to renormalisation. This can lead to undesirable behaviour, where the shield waits until the last moment before intervening, regardless of the agent's long-run preferences.

The mask may come from a safety game, analytic rule, predictive simulation,
learned classifier, or another shielding method, and its guarantee may be
almost-sure, probabilistic, finite-horizon, or best-effort. Let $\Pi_\ssh$
denote all policies, including history-dependent policies, whose action
distribution after every finite history ending in $s$ is supported on
$\ssh(s)$.
For a measurable trace event $\Phi$ and $\beta\in[0,1]$, an underlying
shield may, for example, certify
\begin{equation}
\label{eq:conditional-shield-certificate}
    \inf_{q\in\Pi_\ssh}\Prob_{q,\sinit}[\Phi]\geq\beta .
\end{equation}
Here $\beta=1$ is an almost-sure certificate; best-effort masks may instead
offer only model-relative or empirical evidence.
\ifarxiv
A standard winning-region construction yielding $\beta=1$ is given in \Cref{app:winning-region-shields}.
\fi

\paragraph{Product-of-experts view.}
We observe that classical shielding can be written as a product of experts. For a given safety shield $\ssh$, define the safety expert
$\sse\colon\aS\to\distr(\aA)$ by the uniform distribution over permissible
actions. Then
$\pol_\ssh=\pol\star\sse$, for every state $s\in \aS$ and action $a\in \aA$ s.t. $\ssh(s)\neq\emptyset$
\begin{align}
\label{eq:poe-classical}
    (\pol\star\sse)(s,a)
    & \coloneqq
    \frac{\pol(s,a)\sse(s,a)}
    {\sum_{a'\in\aA}\pol(s,a')\sse(s,a')} \quad \text{where} \\ \quad
    \sse(s,a)
    & \coloneqq
    \frac{\indi[a\in \ssh(s)]}{|\ssh(s)|}.
\end{align}
Hence, a classical shield is a product of two experts: the task-expert $\pol$,
which expresses the agent's task preferences, and the safety expert $\sse$,
which assigns probability zero to impermissible actions. The multiplication
is crucial for strict mask preservation, because any action assigned
probability zero by the safety expert is also assigned probability zero by
the product.
This observation is the key step in generalising classical shields.
Specifically, while classical shields use the product only to remove support,
we allow the modulating expert to express preferences over the remaining
probability mass.

\section{Expert Modulated Safety Shields}
We define expert modulated safety shields using three experts: a task-expert
which represents the agent's policy, a safety-expert which determines which
actions may be taken, and a modulating-expert which determines how probability
mass over those actions is distributed.

\paragraph{Definition.}
Suppose that we are given a task-expert $\pol$, i.e., the agent's policy, and a
safety-expert $\sse$, i.e., the safety shield. Through the product
$\pol\star\sse$ the safety-expert imposes a hard constraint, within which
the task-expert is allowed to move uninhibited. However, we want to
empower safety shields to provide guidance \emph{beyond} the Boolean world
of the safety-expert. To this end, we introduce a third expert, called the
\emph{modulating-expert} $\emod\colon \aS\to\distr(\aA)$. The modulating
expert sits between the soft task-expert and the hard safety-expert. Its
role is to dampen the impact of the safety-expert's Boolean constraints on
the preferred behaviour of the task-expert, with respect to a chosen
measure of interference. This leads to the following definition.
\begin{definition}
An \emph{expert modulated safety shield} is a tuple
$\emss\coloneqq(\sse,\emod,\eweight)$ with a safety-expert
$\sse\colon\aS\to\distr(\aA)$, a modulating-expert
$\emod\colon\aS\to\distr(\aA)$, and an activation-weight
$\eweight\colon\aS\to[0,1]$. For a task-expert $\pol$, it is well-defined when
the denominator below is positive at every state; its induced policy is
$ \pol_{\emss}   \coloneqq
    \pol\star \emod^{\eweight}\star\sse$, where assuming $0^0=1$
\begin{equation}
\label{eq:ems-policy}
 \pol_{\emss}(s,a)
    =
    \frac{
        \pol(s,a)\emod(s,a)^{\eweight(s)}\sse(s,a)
    }{
        \sum_{a'\in\aA}
        \pol(s,a')\emod(s,a')^{\eweight(s)}\sse(s,a')
    }
\end{equation}
\end{definition}

\paragraph{Behaviour.}
The behaviour of an EMS shield is as follows. The safety-expert $\sse$ acts
as a hard mask: if $\sse(s,a)=0$, then $\pol_{\emss}(s,a)=0$. The modulating-expert $\emod$ only affects the relative probabilities of actions that
survive this mask. If $\eweight(s)=0$, the modulating-expert disappears and
$\pol_{\emss}$ reduces to the classical shielded policy $\pol_\ssh$. If
$\eweight(s)>0$, then $\emod$ can express graded preferences among the
permissible actions in $\ssh(s)$.
Moreover, if $\emod(s)$ is uniform on $\ssh(s)$, then the EMS shield
coincides with the classical hard shield. At the other extreme, if
$\emod(s)$ concentrates on a single permissible action, then $\pol_{\emss}$
behaves like a deterministic post-shield at state $s$. Thus, the same formal
object captures both hard action masking and preference-based stochastic
correction\ifarxiv\space (\Cref{lemma:neutral-deterministic-experts})\fi.

\begin{restatable}[Inheritance of the underlying shield guarantee]{theorem}{thmGuaranteeInheritance}
\label{thm:guarantee-inheritance}
Fix an initial state $\sinit$, a trace event $\Phi$, and a bound
$\beta\in[0,1]$. Suppose that the underlying mask $\ssh$ satisfies
\Cref{eq:conditional-shield-certificate}. Then every well-defined EMS policy
$\pol_{\emss}$ using the corresponding safety expert satisfies
\[
    \Prob_{\pol_{\emss},\sinit}[\Phi]\geq\beta .
\]
This conclusion is independent of the modulating expert, its training
procedure, and its activation weight.
\end{restatable}

The masking factor gives
$\supp(\pol_{\emss}(s))\subseteq\ssh(s)$, so EMS inherits rather than
replaces the original certificate: a 90\% guarantee uniform over
mask-respecting policies remains 90\% for any EMS modulator.
\ifarxiv
The proof is in the appendix.
\fi

\paragraph{Multiple modulating experts.}
The product-of-experts view also allows several soft objectives to be
combined without changing the admissible action set or its inherited guarantee. Let
$\emod_1,\ldots,\emod_k\colon\aS\to\distr(\aA)$ be modulating-experts with
activation weights $\eweight_1,\ldots,\eweight_k\colon\aS\to[0,1]$. Then one
may define, provided the denominator is positive at every state,
\[
    \pol_{\emss}(s,a)
    \coloneqq
    \frac{
        \pol(s,a)
        \prod_{i=1}^k \emod_i(s,a)^{\eweight_i(s)}
        \sse(s,a)
    }{
        \sum_{a'\in\aA}
        \pol(s,a')
        \prod_{i=1}^k \emod_i(s,a')^{\eweight_i(s)}
        \sse(s,a')
    } .
\]
Since the safety-expert assigns probability
zero to disallowed actions, the support of $\pol_{\emss}(s)$ remains contained
in $\ssh(s)$. The additional experts only change the relative probabilities
of admissible actions. This preference separation is useful conceptually and
algorithmically: one expert may encode low interference, another smoothness
or control effort, and another task progress, while the safety expert alone
enforces the mask.

\paragraph{Quantifying interference.}
Classical shields are often called minimally interfering if they leave the
agent unchanged until a disallowed action is proposed. This notion is local and
qualitative. By contrast, EMS shields allow us to quantify intervention cost
at a state through the change they induce in the agent's action
distribution. During deployment, these local costs accumulate over time.
Minimising interference therefore requires a forward-looking shield:
changing the action distribution at one state also changes the future states
visited, and hence the total
intervention cost.

\begin{definition}
\label{def:interference}
Let $\dist\colon \distr(\aA)\times\distr(\aA)\to\RN_{\geq 0}$ be a
statistical discrepancy, let $\gamma\in[0,1)$ be a discount factor, let
$\pol\colon\aS\to\distr(\aA)$ be a task expert, and let $\emss$ be an EMS
shield. The \emph{expected discounted interference} from an initial state
$s_0\in\aS$ is
\begin{equation}
\label{eq:interference}
    \inter_{\pol,s_0}(\emss;\dist,\gamma)
    \coloneqq
    \mathbb{E}_{\pol_{\emss},s_0}
    \left[
        \textstyle\sum_{t=0}^{\infty}
        \gamma^t
        \dist\bigl(\pol(S_t),\pol_{\emss}(S_t)\bigr)
    \right].
\end{equation}
\end{definition}

\begin{example}
\label{ex:mdp}
Consider the MDP with state space $\aS=\{s_1,s_2,s_\bot,s_\top\}$ and action
space $\aA=\{a,b\}$, depicted in Figure~\ref{fig:example-mdp}. The state
$s_1$ is initial, $s_\bot$ is an unsafe sink, and $s_\top$ is a safe sink.
Let the agent policy be $\pol(s_1,a)=0.6$, $\pol(s_1,b)=0.4$, $ \pol(s_2,a)=0.8$, and $\pol(s_2,b)=0.2$.
A classical safety shield would allow both actions in $s_1$ and only action $b$ in $s_2$, so it does not interfere at all in $s_1$. If action $a$ is chosen there, the process reaches $s_2$, where the shield must repeatedly
suppress the agent's preferred action $a$.
An EMS shield can reduce this long-run cost by already modulating the action
distribution at $s_1$, assigning more probability to action $b$.
\ifarxiv
In Appendix~\ref{app:sec:discussion}, we show that cost optimality requires a non-trivial modulating expert.
\fi

\begin{figure}
    \centering
  \begin{tikzpicture}[>=stealth, node distance=20mm, on grid, auto]
    \node[circle, draw] (s1) {$s_1$};
    \node[circle, draw, right=of s1] (s2) {$s_2$};
    \node[circle, draw, right=of s2, fill=red!15] (sb) {$s_\bot$};
    \node[circle, draw, left=of s1, fill=green!15] (st) {$s_\top$};

    \draw[->] (s1) -- node[above] {$a$} (s2);
    \draw[->] (s1) -- node[above] {$b$} (st);
    \draw[->] (s2) -- node[above] {$a$} (sb);
    \draw[->] (s2) edge[loop above] node {$b$} ();

    \node[above=6mm of s1] {$\downarrow$};
\end{tikzpicture}
    \caption{MDP from Example~\ref{ex:mdp}. Action $a$ at $s_1$ leads to a
    state where the shield must repeatedly intervene; action $b$ at $s_1$
    leads directly to a safe sink.}
    \label{fig:example-mdp}
\end{figure}
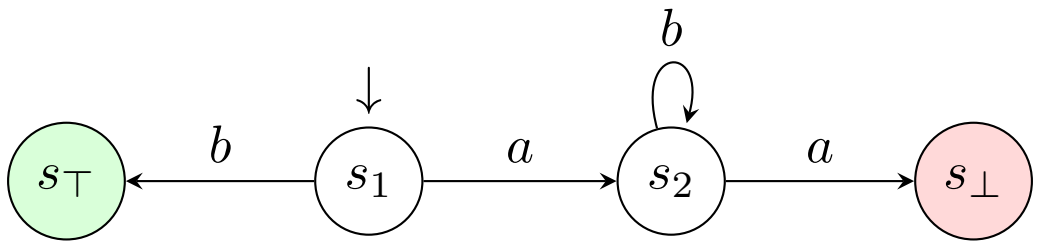
\end{example}

\paragraph{EMS shield synthesis.}
Suppose we are given an agent's policy and our objective is to synthesize a minimally interfering EMS shield. An EMS synthesis instance consists of
$(\mdp,\pol,\dist,\gamma,\eweight,\ssh,\sinit)$, where $\mdp$ is the
environment, $\pol$ is the task expert, $\dist$ is the interference
discrepancy, $\gamma$ is the discount factor, $\eweight$ is the activation
weight, $\ssh$ is the given nonempty action mask, and $\sinit$ is the initial
state. The safety expert $\sse$ is fixed as the uniform distribution on
$\ssh$. The goal is to find a modulating-expert $\emod$ that minimises the
expected discounted interference of the induced product-of-experts policy
$\pol_{\emss}=\pol\star \emod^{\eweight}\star\sse$.

\begin{problem}
\label{prob:synthesis}
Given an instance
$(\mdp,\pol,\dist,\gamma,\eweight,\ssh,\sinit)$ and its fixed safety expert
$\sse$, find a well-defined
$\emod^\star\colon\aS\to\distr(\aA)$ in
\begin{equation}
\label{eq:poe-optimization}
    \argmin_{\emod\colon\aS\to\distr(\aA)}
    \mathbb{E}_{\pol\star\emod^{\eweight}\star\sse,\sinit}
    \left[
        \sum_{t=0}^{\infty} \gamma^t
        \dist\bigl(\pol(S_t),\pol_{\emss}(S_t)\bigr)
    \right].
\end{equation}
\end{problem}
Whenever the mask supplies a certificate of the form
\Cref{eq:conditional-shield-certificate}, every feasible solution inherits
it by \Cref{thm:guarantee-inheritance}; the quantitative optimisation does
not alter the shield's safety claim.

\section{Model-Based EMS Synthesis}
\label{sec:exact-ems-synthesis}

We now solve EMS synthesis in the model-based setting, taking $\ssh$ and
its safety expert as given. This separates the general EMS method from the
construction and strength of the underlying shield. Winning-region synthesis
for finite safety games is one popular way to obtain an almost-sure mask.
\ifarxiv
We give the construction in \Cref{app:winning-region-shields}.
\fi
Here we
solve only the quantitative problem of choosing a distribution over
admissible actions that minimises expected discounted interference.

\subsection{Quantitative synthesis}

Once the admissible action map $\ssh$ has been fixed, the remaining synthesis
problem is purely quantitative. At each state, the EMS shield must
choose a distribution over admissible actions so as to minimise immediate
interference and future expected interference.

\paragraph{Expressibility.}
First, we show that, under the full-support assumption on the agent policy,
a sufficiently expressive modulating-expert can realise any desired
distribution over the admissible actions.

\begin{restatable}[Expressivity on the admissible support]{lemma}{LemExpressivity}
\label{lem:expressivity}
Fix a state $s\in\aS$ with $\eweight(s)>0$. A distribution
$q\in\distr(\aA)$ can be represented as $ q = \pol(s)\star \emod(s)^{\eweight(s)}\star \sse(s)$
for some modulating-expert $\emod(s)\in\distr(\aA)$ if and only if $  \supp(q)\subseteq\supp(\pol(s))\cap\ssh(s).$
In particular, if $\pol(s,a)>0$ for every $a\in\ssh(s)$, then every
distribution supported on $\ssh(s)$ is representable.
\end{restatable}

A consequence of \Cref{lem:expressivity} is that optimisation over modulating-experts can be viewed directly as an optimisation over the shielded policies they induce\ifarxiv\space (\Cref{cor:ems-policy-reduction})\fi. For a state $s\in\aS$, write
\begin{equation}
     \Delta_\ssh(s)
    \coloneqq
    \{q\in\distr(\aA)\mid \supp(q)\subseteq \ssh(s)\}
\end{equation}
for the simplex of distributions supported on the admissible actions.
Whenever $\eweight(s)>0$, \Cref{ass:full-support-policy} implies that every $q\in\Delta_\ssh(s)$ can be represented by a suitable modulating-expert. If $\eweight(s)=0$, the modulating-expert is inactive and the induced distribution is fixed to the classical shielded distribution $\pol_\ssh(s)$.

\paragraph{Outer optimisation.}
After the safety-expert has been fixed, exact EMS synthesis reduces to a
discounted control problem whose actions are themselves distributions over admissible actions. For a candidate shielded policy
$\eta\colon\aS\to\distr(\aA)$ define an induced transition kernel $\trm_\eta$, resulting in the quantitative synthesis problem for $\eta^\star$
\begin{align}
\label{eq:policy-optimization}
    \argmin_{\eta\colon \eta(s)\in\Delta_\ssh(s)} &
    \mathbb{E}_{\eta,\sinit}
    \left[
        \textstyle\sum_{t=0}^{\infty}
        \gamma^t
        \dist\bigl(\pol(S_t),\eta(S_t)\bigr)\right]
        \\
        \text{where} \quad  &\trm_\eta(s,s')    \coloneqq    \textstyle\sum_{a\in\aA}\eta(s,a)\trm(s,a,s').
\end{align}
Every feasible policy in \Cref{eq:policy-optimization} belongs to
$\Pi_\ssh$. It therefore receives exactly the safety statement certified by
the underlying shield, through \Cref{thm:guarantee-inheritance}. The
remaining question is which admissible distribution best preserves the
behaviour of the original policy over time.

\begin{assumption}[Regularity of the discrepancy]
\label{ass:regularity}
For every $s\in\aS$, the set $\Delta_\ssh(s)$ is nonempty, the map
$q\mapsto \dist(\pol(s),q)$ is continuous and bounded on $\Delta_\ssh(s)$, and $\eweight(s)>0$.
\end{assumption}

\begin{restatable}[Bellman equation for exact EMS synthesis]{theorem}{thmBellmanExact}
\label{thm:bellman}
Under \Cref{ass:regularity}, there exists an optimal stationary shielded
policy, with its value function being the unique solution of
\begin{equation}
\label{eq:bellman-VI}
\begin{split}
    V^\star(s)
    =
    \min_{q\in\Delta_\ssh(s)}
    \Bigl\{&
        \dist(\pol(s),q)
        \\
        &+
        \gamma
        \sum_{a\in\aA} q(a)\,C_{V^\star}(s,a)
    \Bigr\},
\end{split}
\end{equation}
where $C_V(s,a)\coloneqq\sum_{s'\in\aS}\trm(s,a,s')V(s')$.
Moreover, any measurable choice of minimiser in \Cref{eq:bellman-VI} defines an optimal shielded policy, and value iteration with the same Bellman operator converges uniformly to $V^\star$.
\end{restatable}

\paragraph{Inner optimisation.}
It is important to note that each value iteration step of~\Cref{thm:bellman} must solve an internal optimisation problem over the admissible set of action distributions.
Specifically, for a fixed value estimate $V$, the state-wise Bellman update becomes
\begin{align}
\label{eq:inner}
    \min_{q\in\Delta_\ssh(s)} &
    \left\{
        \dist(\pol(s),q)
        +
        \gamma
        \textstyle\sum_{a\in\aA} q(a) C_V(s,a)
    \right\},
    \\
    \text{for} \qquad  &
    C_V(s,a)
    \coloneqq
    \textstyle\sum_{s'\in\aS}\trm(s,a,s')V(s').
\end{align}
Here $C_V(s,a)$ is the continuation cost of choosing action $a$ in state
$s$. To solve this inner problem we note that the continuation term is linear in $q$, so the computational structure of the inner problem is determined by the discrepancy $\dist$. In
particular, whenever $q\mapsto\dist(\pol(s),q)$ is convex, \Cref{eq:inner}
is a convex optimisation problem over a simplex of dimension
$|\ssh(s)|-1$ (see Table~\ref{table:discrepancy}\ifarxiv\space and Appendix~\ref{app:sec:discussion}\fi).

\begin{table*}
\centering
\caption{Inner optimisation problems for different interference discrepancies
(see~\ifarxiv
\Cref{lem:common-divergences,lem:reverse-kl-boltzmann,lem:forward-kl-root}\else
\Cref{lem:reverse-kl-boltzmann}\fi).}
\label{table:discrepancy}
\setlength{\tabcolsep}{5pt}
\begin{tabular}{lll}
\toprule
Discrepancy $\dist(\pol(s),q)$ & Inner problem & Interpretation \\
\midrule
$\|\pol(s)-q\|_1$ or $\TV(\pol(s),q)$ & linear program & total rewritten mass \\
$\|\pol(s)-q\|_2^2$ & quadratic program & concentrated correction cost \\
$H^2(\pol(s),q)$ & smooth convex program & geometric reshaping \\
$\boldsymbol{\KL(q\|\pol(s))}$ & \textbf{closed-form Gibbs update} & \textbf{avoid new behaviour} \\
$\KL(\pol_\ssh(s)\|q)$ & one-dimensional root problem & preserve old behaviour \\
$D_f(q\|\pol(s))$ & convex program & generalised reverse divergence \\
$D_f(\pol_\ssh(s)\|q)$ & convex program on domain & generalised forward divergence \\
\bottomrule
\end{tabular}
\end{table*}

\begin{restatable}[Closed form for reverse KL-divergence]{lemma}{reverseKL}
    \label{lem:reverse-kl-boltzmann}
Fix $s\in\aS$, let $V\colon\aS\to\RN$ and $ C_V(s,a)
    \coloneqq
    \sum_{s'\in\aS}\trm(s,a,s')V(s').$
Assume that $\pol(s,a)>0$ for at least one $a\in\ssh(s)$. Then the
optimisation problem Eq.~\eqref{eq:inner} with $\dist(\pol(s),q)=\KL(q\|\pol(s))$ admits the unique minimiser
\[
    q_V(a)
    =
    \frac{
        \indi[a\in\ssh(s)]\pol(s,a)
        \exp\!\bigl(-\gamma C_V(s,a)\bigr)
    }{
        \sum_{b\in\aA}
        \indi[b\in\ssh(s)]\pol(s,b)
        \exp\!\bigl(-\gamma C_V(s,b)\bigr)
    } .
\]
\end{restatable}
Consequently, the exact KL-optimal shielded policy is itself an EMS shield\ifarxiv\space (\Cref{cor:kl-optimum-is-ems})\fi: for every state with $\eweight(s)>0$, it is represented by choosing a modulating expert satisfying
\[
    \emod^\star(s,a)
    \propto
    \exp\!\left(
        -\frac{\gamma C_{V^\star}(s,a)}{\eweight(s)}
    \right)
    \qquad
    \text{for } a\in\ssh(s),
\]
with arbitrary values outside $\ssh(s)$, since these actions are removed by
the safety-expert. The safety-expert $\sse$ enforces the mask, while the
modulating-expert encodes the soft continuation cost.

\paragraph{Discussion.}
This formula illustrates why EMS synthesis is inherently forward-looking. An
action may have small immediate interference but lead to states where the
shield must repeatedly suppress the agent's preferred behaviour; such an
action has large continuation cost and is downweighted. Conversely, an
action may cause a small immediate change to the action distribution but
lead to states in which the agent is naturally aligned with the mask; such an action can be
favoured by the modulating-expert. Classical mask-and-renormalise shielding
ignores this continuation term.
The limitations of the model-based synthesis are clearly the required assumptions, as it requires knowledge of the transition function and the deployed policy, and scalability, as it needs to solve an optimisation problem at every value-iteration step.
These
requirements motivate the data-driven synthesis methods considered next.

\section{Data-Driven EMS Learning}
\label{sec:data-driven-ems-learning}

The exact construction in \Cref{sec:exact-ems-synthesis} assumes that the
transition function is known and that the Bellman update in
\Cref{eq:bellman-VI} can be solved. We now consider the complementary
setting in which the safety-expert is given and the quantitative part of the
shield is learned from interaction. Its mask can be produced by any shielding
method. For example, the winning-region construction\ifarxiv\space in
\Cref{app:winning-region-shields}\fi{} depends only on transition topology\ifarxiv\space
(\Cref{cor:support-only-mask})\fi, whereas the experimental masks in
\Cref{sec:experimental-evaluation} use analytic and simulator-predictive
criteria.
The data-driven problem is
to learn the modulating-expert so as to reduce the expected interference of
the resulting mask-respecting policy.

\subsection{Parametric modulating-experts}
Let $\emod_\theta\colon\aS\to\distr(\aA)$ be a differentiable modulating
expert with parameter $\theta\in\Theta$. Together with the fixed safety
expert $\sse$ and activation weight $\eweight$, it induces the shielded
policy $ \eta_\theta(s,a)\coloneqq   (\pol\star \emod_\theta^{\eweight}\star\sse)(s,a)$ defined as
\begin{equation}
\label{eq:parametric-ems-policy}
  \eta_\theta(s,a)
    =
    \frac{
        \pol(s,a)\emod_\theta(s,a)^{\eweight(s)}\sse(s,a)
    }{
        \sum_{b\in\aA}
        \pol(s,b)\emod_\theta(s,b)^{\eweight(s)}\sse(s,b)
    } .
\end{equation}
Thus, the data-driven setting uses exactly the same product-of-experts
structure as the model-based setting. The difference is only that the
modulating expert is not obtained by solving the Bellman equation
explicitly, but is updated from sampled trajectories. For a fixed parameter $\theta$ the data-driven objective is to minimise the local interference cost $c_\theta(s)$
\begin{align}
\label{eq:data-driven-objective}
    J(\theta)
    &\coloneqq
    \mathbb{E}_{\eta_\theta,\sinit}
    \left[
        \sum_{t=0}^{\infty}
        \gamma^t c_\theta(S_t)
    \right],
    \\ \nonumber
    c_\theta(s)
    &\coloneqq
    \dist\bigl(\pol(s),\eta_\theta(s)\bigr).
\end{align}
This is the parametric analogue of \Cref{eq:policy-optimization}. In the
model-based case, the optimisation ranges over all admissible distributions
$\eta(s)\in\Delta_\ssh(s)$. In the data-driven case, the optimisation is
restricted to the family $\{\emod_\theta\}_{\theta\in \Theta}$, and the objective is
estimated from interaction rather than computed from $\trm$.

\begin{figure*}[t]
    \centering
    \includegraphics[width=0.98\linewidth]{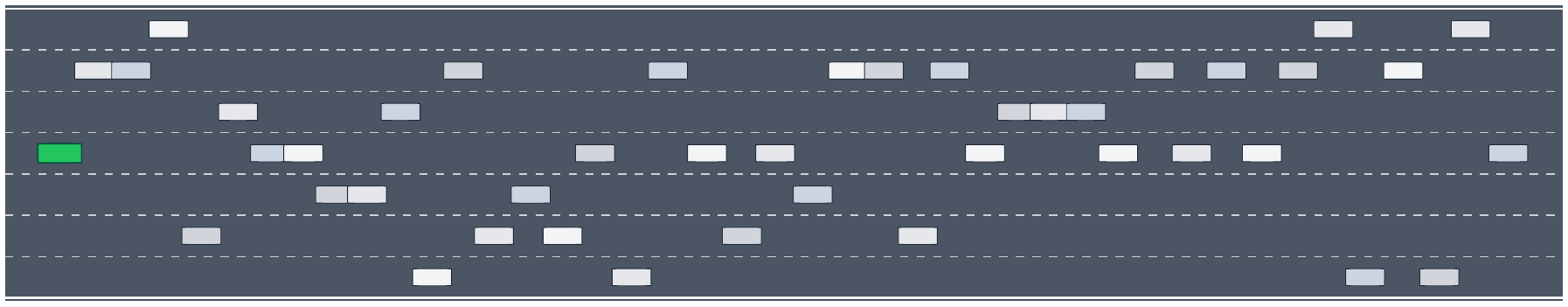}
    \caption{Dense seven-lane highway: 42 traffic vehicles and the ego.}
    \label{fig:highway-main-environment}
\end{figure*}

\subsection{Guarantee preservation during online learning}

At deployment time, the shield observes the current state $S_t$, queries
the agent distribution $\pol(S_t)$, forms $\eta_\theta(S_t)$ by
\Cref{eq:parametric-ems-policy}, samples $A_t\sim\eta_\theta(S_t)$, and
observes the next state. The parameter $\theta$ may then be updated using
the observed interference cost.

The guarantee inherited from the underlying shield is independent of this
update.

\begin{restatable}[Guarantee preservation in data-driven EMS learning]{lemma}{lemOnlineSafety}
\label{lem:online-safety}
Assume that the normalising constant in
\Cref{eq:parametric-ems-policy} is positive for every
$(\theta,s)\in\Theta\times\aS$. Then $\eta_\theta\in\Pi_\ssh$ for every
$\theta$, as does the adaptive policy $\eta^{\mathrm{ad}}$ induced when
$\theta$ is updated between decisions. If the underlying shield certifies
\Cref{eq:conditional-shield-certificate}, then
$\Prob_{\eta^{\mathrm{ad}},\sinit}[\Phi]\geq\beta$.
\end{restatable}

Hence data-driven learning only affects the relative probabilities of
actions that already survive the hard mask. Disallowed actions are never
sampled for exploration.

\subsection{Policy-gradient learning}

The objective in \Cref{eq:data-driven-objective} can be optimised using
standard policy-gradient or actor-critic estimators. Its gradient has two
terms: a direct term, because changing $\theta$ changes the local
discrepancy, and a trajectory term, because changing $\theta$ changes the
future state distribution\ifarxiv\space (\Cref{lem:ems-policy-gradient})\fi:
\begin{multline}
\label{eq:data-driven-gradient}
    \nabla J(\theta)
    =
    \mathbb{E}_{\eta_\theta,\sinit}
    \Bigl[
        \sum_{t=0}^{\infty}\gamma^t\nabla c_\theta(S_t)
    \\
    {}+
    \sum_{t=0}^{\infty}\gamma^t
    G_t^\theta\,
    \nabla\log \eta_\theta(S_t,A_t)
    \Bigr],
\end{multline}
where $G_t^\theta\coloneqq\sum_{k=0}^{\infty}\gamma^k c_\theta(S_{t+k})$.
For positive differentiable parametrisations of $\emod_\theta$, the score
of the product-of-experts policy has the simple form\ifarxiv\space (\Cref{lem:ems-score})\fi
\begin{multline*}
    \nabla\log \eta_\theta(s,a)
    =
    \eweight(s)
    \Bigl(
        \nabla\log \emod_\theta(s,a)
    \\
    {}-
    \sum_{b\in\aA}\eta_\theta(s,b)\,
    \nabla\log \emod_\theta(s,b)
    \Bigr).
\end{multline*}
The safety expert does not appear in the derivative except through the
support of $\eta_\theta$: it fixes which actions are admissible, while the
modulating expert determines how probability mass is distributed among
them.
We can expect convergence under standard RL conditions\ifarxiv\space (see~\Cref{thm:online-convergence})\fi.

\section{Experimental Evaluation}
\label{sec:experimental-evaluation}

In this section, we evaluate EMS shields empirically against baseline classical shields.
Since the admitted actions are the same, the only difference between them is in
terms of interference with the underlying agent.
Therefore, we measure discounted reverse-KL divergence
from the unshielded agent over episodes.
We also include an extra baseline, \emph{Greedy-H2}, which explores the state-action space up to horizon 2, and
chooses greedily the action, among those safe, that has less expected interference in the given horizon.
Our empirical evaluation is based on the following research questions:

\noindent\textbf{(RQ1)} Do EMS shields interfere less than the baselines, both classical shielding and Greedy-H2?

\noindent\textbf{(RQ2)} Are task performance and support restriction preserved in EMS shields?

\noindent\textbf{(RQ3)} Is EMS online computational cost efficient compared to the baselines?

The full evaluation takes about 60 hours on a MacBook M2 with 24 GB of memory.
\ifarxiv
Appendix~\ref{sec:more-experiments} gives further experimental details.
\fi

\paragraph{Environment and actors.}
We build our environments using HighwayEnv~\cite{highway-env}, a tactical driving simulator with discrete lane
changes, speed changes, and a fine action control,
widely used to benchmark control methods.
We use five road settings: dense and sparse wide highways, an unsignalised intersection, a roundabout, and a
staggered platoon\ifarxiv, illustrated in \Cref{fig:highwayenvs}\fi.
Both dense and sparse highways are considered with 7 and 9 lanes, giving a total of 7 environment conditions.
Each condition is configured with a fixed world size and fixed number of vehicles,
and different scenarios are sampled by initializing the vehicles at random positions.

We train five assertive PPO agents~\cite{schulman2017proximal} independently for 30k interactions.
We independently train the EMS energy network for 3k interactions on the dense highway only.

\paragraph{Shielding methods.}
To increase the variety of our benchmark, we use two types of shields for action masking: an RSS-inspired shield~\cite{shalev2017formal}
and a bounded-horizon viability shield.
\ifarxiv
See Appendix~\ref{app:highwayenv-details} for implementation details.
\fi

We test three shielding methods, all based on the same action mask $\ssh$.
Since all three methods place zero probability outside the safe actions,
they inherit the same safety guarantees and differ only in how they spread mass over $\ssh(s)$.
\emph{Classical} corresponds to the standard safety shield of \citet{AlshiekhBEKNT18},
in our terms, the renormalised policy $\pol_\ssh$ of \Cref{eq:classical-shield}.
\emph{EMS} is the learned modulator $\eta_\theta$ of
\Cref{eq:parametric-ems-policy}, evaluated in one forward pass.
\emph{Greedy-H2} is a training free horizon 2 greedy planner:
it simulates each admitted action $a$, reads the classical interference $C_1(s'_a)$ expected at the successor states, and sets
\[
    q_{\mathrm{H2}}(s,a)
    \propto
    \pol(s,a)\,\indi[a\in\ssh(s)]
    \exp\!\bigl(-\gamma C_1(s'_a)\bigr) ,
\]
i.e., the update of \Cref{lem:reverse-kl-boltzmann} with the continuation cost
truncated after one step. The contrast is thus between foresight paid for
online at every decision and foresight amortised offline into weights. Because
the support is shared, any guarantee holding uniformly over $\Pi_\ssh$
transfers to all three methods.

\paragraph{Evaluation design.}
Across four road geometries and five scenario types, we evaluate 4800
matched scenarios (14400 method-episodes) in seven conditions.
Each triplet starts from the
same simulator state and uses the same random-action tape; each condition uses
five trained agents.

\begin{figure}[t]
    \centering
    \includegraphics[width=\linewidth]{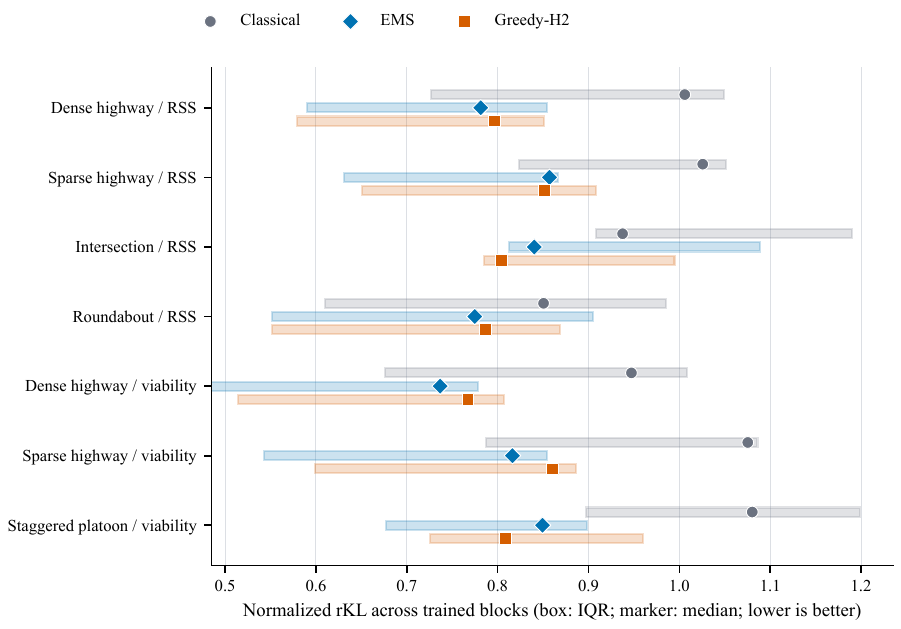}
    \caption{Interference results}
    \label{fig:highway-main}
\end{figure}

\paragraph{Interference (RQ1).}
\Cref{fig:highway-main} reports the reverse KL divergence of the different methods and conditions.
EMS lowers
normalised discounted reverse-KL relative to Classical in every condition, by
$0.0751$--$0.2322$; Greedy-H2 also improves throughout.
Against Greedy-H2, EMS
is better by about $0.03$ in highways, H2 is better at the
intersection, and the other conditions are on par.

\paragraph{Task performance and support (RQ2).}
The 7200 simulator episodes with viability shields contain no collisions or
road departures. On the other hand, the RSS-based shields do contain some safety violations, primarily in intersections and roundabouts.
In both cases, EMS, Classical, and Greedy-H2 show no meaningful difference in task loss or number of safety violations.

\paragraph{Computational cost (RQ3).}
\Cref{tab:highway-main-runtime} shows that Classical and EMS have the same computational cost, while Greedy-H2 takes about 4 times more time to complete each episode.

\begin{table}[t]
    \centering
    \footnotesize
    \setlength{\tabcolsep}{3pt}
    \begin{tabular}{@{}ccc@{}}
        \toprule
        Classical & EMS & Greedy-H2 \\
        \midrule
        3.86 (1.01--14.43) & 3.90 (1.03--15.03) &
        18.15 (4.15--68.03) \\
        \bottomrule
    \end{tabular}
    \caption{Episode computation time in seconds across all 4800
    executions per method, reported as median ($Q_1$--$Q_3$).}
    \label{tab:highway-main-runtime}
\end{table}

\section{Related Work}
Safe reinforcement learning, surveyed in  \cite{garcia2015comprehensive,gu2024review,wachi2024survey}, either optimizes constraints during learning or intervenes around the learner. Constrained MDPs and safe-exploration methods \cite{altman1999constrained,achiam2017constrained,chow2018lyapunov,turchetta2016safe,moldovan2012safe,berkenkamp2017safe,dalal2018safe,ray2019benchmarking} provide constrained updates, safe sets, or safety layers, but usually integrate safety into the learner rather than as a separate runtime composition. \cite{junges2016safety,hunt2021verifiably} add formal permissive strategies or verifiable monitors; EMS is close in spirit, but optimizes long-run interference under restricted support.

Safety shielding~\cite{AlshiekhBEKNT18} consists of synthesizing a runtime monitor that overrides actions only when a violation is imminent. \cite{jansen2020} replaces this binary view with probabilistic shields that use model-checking probabilities of critical decisions to trade progress for high-probability safety. \cite{carr2023safe} extend shielding toward partial observability and~\cite{Cano2023} to delayed information, while \cite{pranger2021adaptive,koenighofer2023online,BrorholtGJLS26} make the shield itself adaptive or compute it online during execution.
Recent work also explores shields with soft enforcement while still keeping strict guarantees:
\cite{CanoHK26b} extend shields to higher order safety properties, and~\cite{CanoHK26} studies interventions based on an energy analogue for group fairness properties. \cite{yang2023safe} makes logical shielding differentiable for policy-gradient learning, and \cite{hamel2025probabilistic,odriozola2025towards} scale or robustify probabilistic shielding through state augmentation and adaptive constraints. These methods mainly decide which actions to block. EMS preserves that hard support restriction and inherits the corresponding shield-dependent guarantee, but adds a modulating expert that reweights only actions that survive the shield. Invalid-action masking \cite{huang2022closer} is related at the policy-gradient level, but lacks an explicit long-run interference objective. In continuous control, model-predictive shielding \cite{li2020robustmps} and analytic safety layers \cite{dalal2018safe} share the deployment-time, minimum-intervention viewpoint, but operate by projecting or overriding a single proposed action rather than reshaping a discrete distribution over the admissible support.
Apart from substantive theoretical work developing shielding approaches, there is also growing interest to integrate this methodology into industrial applications~\cite{ODRIOZOLAOLALDE2026200729}.

The product-of-experts view follows probabilistic composition by multiplication and renormalization \cite{hinton2002training}. Related RL and control work composes optimal controllers, maximum-entropy policies, or multiplicative primitives \cite{todorov2009compositionality,haarnoja2018composable,peng2019mcp}, and KL-regularized formulations yield exponential reweightings of behaviour through linearly solvable MDPs \cite{todorov2006lmdp}, relative entropy policy search \cite{peters2010reps}, and maximum a posteriori policy optimisation \cite{abdolmaleki2018mpo}. Other specification-guided alternatives include restraining bolts \cite{degiacomo2019foundations,degiacomo2020restraining}, which reshape goals through temporal-logic rewards, and CBF/reachability safety filters \cite{ames2017control,fisac2019general,cheng2019end,taylor2020learning}, which enforce continuous-state invariance by control optimization. These methods are complementary to EMS, whose contribution is to sit at the intersection of runtime shielding, KL-regularized control, and an explicit discounted-interference objective: it strictly preserves the shield's mask and thereby inherits any guarantee uniform over that support, while aiming to preserve the deployed policy's behaviour under the intervention.

\section{Conclusion}
We introduced expert modulated safety shields, a product-of-experts formulation that separates hard safety from soft behavioral steering. The safety expert fixes the admissible support, while a modulating expert reweights only safe actions to reduce expected discounted interference.
In our experiments, EMS shields reduce interference compared with classical shields and match the greedy optimiser at a much lower computational cost, making EMS the best alternative at runtime. While our experiments validate the mechanism, performance on realistic large-scale problems will probably present further practical challenges.

We plan to extend EMS shields to larger, partially observable, and continuous-control domains, where admissible supports may need to be learned or approximated. We also plan to study combinations of modulating experts for interference, smoothness, progress, and inertia.

\section*{Acknowledgements}
This research was funded in whole or in part by
the European Research Council under Grant No.~ERC-2020-AdG 101020093 (VAMOS);
the ISTA Responsible AI Program, made possible through the support of Garrett Camp and the Camp Foundation;
and EPSRC grant EP/Y028872/1, Mathematical Foundations of Intelligence: An ``Erlangen Programme'' for AI.

\bibliography{references}

@inproceedings{abdolmaleki2018mpo,
  author    = {Abbas Abdolmaleki and Jost Tobias Springenberg and Yuval Tassa and R{\'e}mi Munos and Nicolas Heess and Martin Riedmiller},
  title     = {Maximum a Posteriori Policy Optimisation},
  booktitle = {International Conference on Learning Representations},
  year      = {2018},
  url       = {https://openreview.net/forum?id=S1ANxQW0b}
}

@inproceedings{achiam2017constrained,
  author    = {Achiam, Joshua and Held, David and Tamar, Aviv and Abbeel, Pieter},
  title     = {Constrained Policy Optimization},
  booktitle = {Proceedings of the 34th International Conference on Machine Learning},
  pages     = {22--31},
  year      = {2017},
  editor    = {Precup, Doina and Teh, Yee Whye},
  volume    = {70},
  series    = {Proceedings of Machine Learning Research},
  publisher = {PMLR},
  url       = {https://proceedings.mlr.press/v70/achiam17a.html}
}

@inproceedings{AlshiekhBEKNT18,
  author       = {Mohammed Alshiekh and
                  Roderick Bloem and
                  R{\"{u}}diger Ehlers and
                  Bettina K{\"{o}}nighofer and
                  Scott Niekum and
                  Ufuk Topcu},
  title        = {Safe Reinforcement Learning via Shielding},
  booktitle    = {{AAAI}},
  pages        = {2669--2678},
  publisher    = {{AAAI} Press},
  year         = {2018}
}

@book{altman1999constrained,
  author    = {Altman, Eitan},
  title     = {Constrained Markov Decision Processes},
  publisher = {Chapman and Hall/CRC},
  address   = {Boca Raton, FL},
  year      = {1999},
  isbn      = {9780849303821},
  doi       = {10.1201/9781315140223},
  url       = {https://doi.org/10.1201/9781315140223}
}

@article{ames2017control,
  author  = {Ames, Aaron D. and Xu, Xiangru and Grizzle, Jessy W. and Tabuada, Paulo},
  title   = {Control Barrier Function Based Quadratic Programs for Safety Critical Systems},
  journal = {IEEE Transactions on Automatic Control},
  volume  = {62},
  number  = {8},
  pages   = {3861--3876},
  year    = {2017},
  doi     = {10.1109/TAC.2016.2638961},
  url     = {https://doi.org/10.1109/TAC.2016.2638961}
}

@inproceedings{berkenkamp2017safe,
  author    = {Berkenkamp, Felix and Turchetta, Matteo and Schoellig, Angela P. and Krause, Andreas},
  title     = {Safe Model-Based Reinforcement Learning with Stability Guarantees},
  booktitle = {Advances in Neural Information Processing Systems 30},
  pages     = {908--918},
  year      = {2017},
  url       = {https://papers.neurips.cc/paper/6692-safe-model-based-reinforcement-learning-with-stability-guarantees}
}

@inproceedings{BrorholtGJLS26,
  author       = {Astrid Horn Brorholt and
                  Maris F. L. Galesloot and
                  Nils Jansen and
                  Kim Guldstrand Larsen and
                  Christian Schilling},
  title        = {Adaptive Probabilistic Shielding by Learning MDPs for Safe Reinforcement
                  Learning},
  booktitle    = {{RV}},
  series       = {Lecture Notes in Computer Science},
  volume       = {17117},
  pages        = {41--60},
  publisher    = {Springer},
  year         = {2026}
}

@inproceedings{Cano2023,
  title={Safety Shielding under Delayed Observation},
  author={{Cano Córdoba}, Filip and Palmisano, Alexander and Fränzle, Martin and Bloem, Roderick and Könighofer, Bettina},
  booktitle={Proceedings of the International Conference on Automated Planning and Scheduling},
  volume={33},
  pages={80-85},
  year={2023}
}

@inproceedings{CanoHK26,
  author       = {Filip Cano and
                  Thomas A. Henzinger and
                  Konstantin Kueffner},
  title        = {Energy Shields for Fairness},
  booktitle    = {Proceedings of ACM Conference on Fairness, Accountability, and Transparency (FAccT)},
  publisher    = {ACM},
  year         = {2026}
}

@inproceedings{CanoHK26b,
  author       = {Filip Cano and
                  Thomas A. Henzinger and
                  Konstantin Kueffner},
  title        = {Shielding for Higher-Order Safety},
  booktitle    = {Proceedings of the International Conference on Runtime Verification (RV)},
  publisher    = {Springer LNCS},
  year         = {2026}
}

@article{carr2023safe,
  author  = {Carr, Steven and Jansen, Nils and Junges, Sebastian and Topcu, Ufuk},
  title   = {Safe Reinforcement Learning via Shielding under Partial Observability},
  journal = {Proceedings of the AAAI Conference on Artificial Intelligence},
  volume  = {37},
  number  = {12},
  pages   = {14748--14756},
  year    = {2023},
  doi     = {10.1609/aaai.v37i12.26723},
  url     = {https://doi.org/10.1609/aaai.v37i12.26723}
}

@article{cheng2019end,
  author  = {Cheng, Richard and Orosz, G{\'a}bor and Murray, Richard M. and Burdick, Joel W.},
  title   = {End-to-End Safe Reinforcement Learning through Barrier Functions for Safety-Critical Continuous Control Tasks},
  journal = {Proceedings of the AAAI Conference on Artificial Intelligence},
  volume  = {33},
  number  = {01},
  pages   = {3387--3395},
  year    = {2019},
  doi     = {10.1609/aaai.v33i01.33013387},
  url     = {https://doi.org/10.1609/aaai.v33i01.33013387}
}

@inproceedings{chow2018lyapunov,
  author    = {Chow, Yinlam and Nachum, Ofir and Duenez-Guzman, Edgar and Ghavamzadeh, Mohammad},
  title     = {A Lyapunov-Based Approach to Safe Reinforcement Learning},
  booktitle = {Advances in Neural Information Processing Systems 31},
  pages     = {8092--8101},
  year      = {2018},
  url       = {https://papers.neurips.cc/paper/8032-a-lyapunov-based-approach-to-safe-reinforcement-learning}
}

@article{dalal2018safe,
  author  = {Dalal, Gal and Dvijotham, Krishnamurthy and Vecerik, Matej and Hester, Todd and Paduraru, Cosmin and Tassa, Yuval},
  title   = {Safe Exploration in Continuous Action Spaces},
  journal = {arXiv preprint arXiv:1801.08757},
  year    = {2018},
  doi     = {10.48550/arXiv.1801.08757},
  url     = {https://arxiv.org/abs/1801.08757}
}

@inproceedings{degiacomo2019foundations,
  author    = {De Giacomo, Giuseppe and Iocchi, Luca and Favorito, Marco and Patrizi, Fabio},
  title     = {Foundations for Restraining Bolts: Reinforcement Learning with {LTLf}/{LDLf} Restraining Specifications},
  booktitle = {Proceedings of the Twenty-Ninth International Conference on Automated Planning and Scheduling},
  volume    = {29},
  pages     = {128--136},
  year      = {2019},
  doi       = {10.1609/icaps.v29i1.3549},
  url       = {https://doi.org/10.1609/icaps.v29i1.3549}
}

@article{degiacomo2020restraining,
  author  = {De Giacomo, Giuseppe and Iocchi, Luca and Favorito, Marco and Patrizi, Fabio},
  title   = {Restraining Bolts for Reinforcement Learning Agents},
  journal = {Proceedings of the AAAI Conference on Artificial Intelligence},
  volume  = {34},
  number  = {09},
  pages   = {13659--13662},
  year    = {2020},
  doi     = {10.1609/aaai.v34i09.7114},
  url     = {https://doi.org/10.1609/aaai.v34i09.7114}
}

@article{fisac2019general,
  author  = {Fisac, Jaime F. and Akametalu, Anayo K. and Zeilinger, Melanie N. and Kaynama, Shahab and Gillula, Jeremy and Tomlin, Claire J.},
  title   = {A General Safety Framework for Learning-Based Control in Uncertain Robotic Systems},
  journal = {IEEE Transactions on Automatic Control},
  volume  = {64},
  number  = {7},
  pages   = {2737--2752},
  year    = {2019},
  doi     = {10.1109/TAC.2018.2876389},
  url     = {https://doi.org/10.1109/TAC.2018.2876389}
}

@article{garcia2015comprehensive,
  author  = {Garc{\'i}a, Javier and Fern{\'a}ndez, Fernando},
  title   = {A Comprehensive Survey on Safe Reinforcement Learning},
  journal = {Journal of Machine Learning Research},
  volume  = {16},
  number  = {42},
  pages   = {1437--1480},
  year    = {2015},
  url     = {https://jmlr.org/papers/v16/garcia15a.html}
}

@article{gu2024review,
  author  = {Gu, Shangding and Yang, Long and Du, Yali and Chen, Guang and Walter, Florian and Wang, Jun and Knoll, Alois},
  title   = {A Review of Safe Reinforcement Learning: Methods, Theories, and Applications},
  journal = {IEEE Transactions on Pattern Analysis and Machine Intelligence},
  volume  = {46},
  number  = {12},
  pages   = {11216--11235},
  year    = {2024},
  doi     = {10.1109/TPAMI.2024.3457538},
  url     = {https://doi.org/10.1109/TPAMI.2024.3457538}
}

@inproceedings{haarnoja2018composable,
  title={Composable deep reinforcement learning for robotic manipulation},
  author={Haarnoja, Tuomas and Pong, Vitchyr and Zhou, Aurick and Dalal, Murtaza and Abbeel, Pieter and Levine, Sergey},
  booktitle={2018 IEEE international conference on robotics and automation (ICRA)},
  pages={6244--6251},
  year={2018},
  organization={IEEE}
}

@article{hamel2025probabilistic,
  author  = {{Hamel-De le Court}, Edwin and Belardinelli, Francesco and Goodall, Alexander W.},
  title   = {Probabilistic Shielding for Safe Reinforcement Learning},
  journal = {Proceedings of the AAAI Conference on Artificial Intelligence},
  volume  = {39},
  number  = {15},
  pages   = {16091--16099},
  year    = {2025},
  doi     = {10.1609/aaai.v39i15.33767},
  url     = {https://doi.org/10.1609/aaai.v39i15.33767}
}

@misc{highway-env,
  author = {Leurent, Edouard},
  title = {An Environment for Autonomous Driving Decision-Making},
  year = {2018},
  publisher = {GitHub},
  journal = {GitHub repository},
  howpublished = {\url{https://github.com/Farama-Foundation/HighwayEnv}},
}

@article{hinton2002training,
  author  = {Hinton, Geoffrey E.},
  title   = {Training Products of Experts by Minimizing Contrastive Divergence},
  journal = {Neural Computation},
  volume  = {14},
  number  = {8},
  pages   = {1771--1800},
  year    = {2002},
  doi     = {10.1162/089976602760128018},
  url     = {https://doi.org/10.1162/089976602760128018}
}

@inproceedings{huang2022closer,
  author    = {Huang, Shengyi and Onta{\~n}{o}n, Santiago},
  title     = {A Closer Look at Invalid Action Masking in Policy Gradient Algorithms},
  booktitle = {Proceedings of the Thirty-Fifth International Florida Artificial Intelligence Research Society Conference},
  year      = {2022},
  doi       = {10.32473/flairs.v35i.130584},
  url       = {https://doi.org/10.32473/flairs.v35i.130584}
}

@inproceedings{hunt2021verifiably,
  author    = {Hunt, Nathan and Fulton, Nathan and Magliacane, Sara and Hoang, Trong Nghia and Das, Subhro and Solar-Lezama, Armando},
  title     = {Verifiably Safe Exploration for End-to-End Reinforcement Learning},
  booktitle = {{HSCC} '21: 24th {ACM} International Conference on Hybrid Systems: Computation and Control},
  pages     = {14:1--14:11},
  year      = {2021},
  doi       = {10.1145/3447928.3456653},
  url       = {https://doi.org/10.1145/3447928.3456653}
}

@InProceedings{jansen2020,
  author =	{Jansen, Nils and K\"{o}nighofer, Bettina and Junges, Sebastian and Serban, Alex and Bloem, Roderick},
  title =	{{Safe Reinforcement Learning Using Probabilistic Shields}},
  booktitle =	{31st International Conference on Concurrency Theory (CONCUR 2020)},
  pages =	{3:1--3:16},
  series =	{Leibniz International Proceedings in Informatics (LIPIcs)},
  ISBN =	{978-3-95977-160-3},
  ISSN =	{1868-8969},
  year =	{2020},
  volume =	{171},
  editor =	{Konnov, Igor and Kov\'{a}cs, Laura},
  publisher =	{Schloss Dagstuhl -- Leibniz-Zentrum f{\"u}r Informatik}
}

@inproceedings{junges2016safety,
  author    = {Junges, Sebastian and Jansen, Nils and Dehnert, Christian and Topcu, Ufuk and Katoen, Joost-Pieter},
  title     = {Safety-Constrained Reinforcement Learning for {MDP}s},
  booktitle = {Tools and Algorithms for the Construction and Analysis of Systems},
  series    = {Lecture Notes in Computer Science},
  volume    = {9636},
  pages     = {130--146},
  publisher = {Springer},
  year      = {2016},
  doi       = {10.1007/978-3-662-49674-9_8},
  url       = {https://doi.org/10.1007/978-3-662-49674-9_8}
}

@article{koenighofer2023online,
  author  = {Bettina K{\"o}nighofer and Julian Rudolf and Alexander Palmisano and Martin Tappler and Roderick Bloem},
  title   = {Online Shielding for Reinforcement Learning},
  journal = {Innovations in Systems and Software Engineering},
  volume  = {19},
  number  = {4},
  pages   = {379--394},
  year    = {2023},
  doi     = {10.1007/s11334-022-00480-4}
}

@inproceedings{li2020robustmps,
  author    = {Shuo Li and Osbert Bastani},
  title     = {Robust Model Predictive Shielding for Safe Reinforcement Learning with Stochastic Dynamics},
  booktitle = {2020 IEEE International Conference on Robotics and Automation (ICRA)},
  pages     = {7166--7172},
  publisher = {IEEE},
  year      = {2020},
  doi       = {10.1109/ICRA40945.2020.9196867}
}

@inproceedings{moldovan2012safe,
  author    = {Moldovan, Teodor Mihai and Abbeel, Pieter},
  title     = {Safe Exploration in Markov Decision Processes},
  booktitle = {Proceedings of the 29th International Conference on Machine Learning},
  pages     = {1451--1458},
  year      = {2012},
  publisher = {Omnipress},
  url       = {https://icml.cc/2012/papers/838.pdf}
}

@article{odriozola2025towards,
  author  = {Odriozola-Olalde, Haritz and Zamalloa, Maider and Arana-Arexolaleiba, Nestor and Perez-Cerrolaza, Jon},
  title   = {Towards Robust Shielded Reinforcement Learning Through Adaptive Constraints and Exploration: The Fear Field Framework},
  journal = {Engineering Applications of Artificial Intelligence},
  volume  = {144},
  pages   = {110055},
  year    = {2025},
  doi     = {10.1016/j.engappai.2025.110055},
  url     = {https://doi.org/10.1016/j.engappai.2025.110055}
}

@article{ODRIOZOLAOLALDE2026200729,
title = {Shielded reinforcement learning for industrial applications: A systematic literature survey},
journal = {Intelligent Systems with Applications},
pages = {200729},
year = {2026},
issn = {2667-3053},
doi = {https://doi.org/10.1016/j.iswa.2026.200729},
author = {Haritz Odriozola-Olalde and Filip Cano and Bettina Könighofer and Nestor Arana-Arexolaleiba and Maider Zamalloa and Jon Perez-Cerrolaza}
}

@inproceedings{peng2019mcp,
  author    = {Peng, Xue Bin and Chang, Michael and Zhang, Grace and Abbeel, Pieter and Levine, Sergey},
  title     = {{MCP}: Learning Composable Hierarchical Control with Multiplicative Compositional Policies},
  booktitle = {Advances in Neural Information Processing Systems 32},
  pages     = {3681--3692},
  year      = {2019},
  url       = {https://proceedings.neurips.cc/paper/2019/hash/95192c98732387165bf8e396c0f2dad2-Abstract.html}
}

@inproceedings{peters2010reps,
  author  = {Jan Peters and Katharina M{\"u}lling and Yasemin Alt{\"u}n},
  title   = {Relative Entropy Policy Search},
  booktitle = {Proceedings of the Twenty-Fourth AAAI Conference on Artificial Intelligence},
  pages   = {1607--1612},
  year    = {2010},
  doi     = {10.1609/aaai.v24i1.7727}
}

@inproceedings{pranger2021adaptive,
  author    = {Stefan Pranger and Bettina K{\"o}nighofer and Martin Tappler and Martin Deixelberger and Nils Jansen and Roderick Bloem},
  title     = {Adaptive Shielding under Uncertainty},
  booktitle = {2021 American Control Conference (ACC)},
  pages     = {3467--3474},
  publisher = {IEEE},
  year      = {2021},
  doi       = {10.23919/ACC50511.2021.9482889}
}

@misc{ray2019benchmarking,
    author = {Ray, Alex and Achiam, Joshua and Amodei, Dario},
    title = {{Benchmarking Safe Exploration in Deep Reinforcement Learning}},
    year = {2019}
}

@article{schulman2017proximal,
  title={Proximal policy optimization algorithms},
  author={Schulman, John and Wolski, Filip and Dhariwal, Prafulla and Radford, Alec and Klimov, Oleg},
  journal={arXiv preprint arXiv:1707.06347},
  year={2017}
}

@article{shalev2017formal,
  title={On a formal model of safe and scalable self-driving cars},
  author={Shalev-Shwartz, Shai and Shammah, Shaked and Shashua, Amnon},
  journal={arXiv preprint arXiv:1708.06374},
  year={2017}
}

@inproceedings{taylor2020learning,
  author    = {Taylor, Andrew and Singletary, Andrew and Yue, Yisong and Ames, Aaron},
  title     = {Learning for Safety-Critical Control with Control Barrier Functions},
  booktitle = {Proceedings of the 2nd Conference on Learning for Dynamics and Control},
  pages     = {708--717},
  year      = {2020},
  editor    = {Bayen, Alexandre M. and Jadbabaie, Ali and Pappas, George and Parrilo, Pablo A. and Recht, Benjamin and Tomlin, Claire and Zeilinger, Melanie},
  volume    = {120},
  series    = {Proceedings of Machine Learning Research},
  publisher = {PMLR},
  url       = {https://proceedings.mlr.press/v120/taylor20a.html}
}

@inproceedings{todorov2006lmdp,
  author    = {Emanuel Todorov},
  title     = {Linearly-Solvable Markov Decision Problems},
  booktitle = {Advances in Neural Information Processing Systems 19},
  pages     = {1369--1376},
  year      = {2006}
}

@inproceedings{todorov2009compositionality,
  author    = {Todorov, Emanuel},
  title     = {Compositionality of Optimal Control Laws},
  booktitle = {Advances in Neural Information Processing Systems 22},
  pages     = {1856--1864},
  year      = {2009},
  url       = {https://proceedings.neurips.cc/paper/2009/hash/3eb71f6293a2a31f3569e10af6552658-Abstract.html}
}

@inproceedings{turchetta2016safe,
  author    = {Turchetta, Matteo and Berkenkamp, Felix and Krause, Andreas},
  title     = {Safe Exploration in Finite Markov Decision Processes with Gaussian Processes},
  booktitle = {Advances in Neural Information Processing Systems 29},
  pages     = {4312--4320},
  year      = {2016},
  url       = {https://papers.neurips.cc/paper/6358-safe-exploration-in-finite-markov-decision-processes-with-gaussian-processes}
}

@inproceedings{wachi2024survey,
  author    = {Wachi, Akifumi and Shen, Xun and Sui, Yanan},
  title     = {A Survey of Constraint Formulations in Safe Reinforcement Learning},
  booktitle = {Proceedings of the Thirty-Third International Joint Conference on Artificial Intelligence, {IJCAI-24}},
  publisher = {International Joint Conferences on Artificial Intelligence Organization},
  editor    = {Larson, Kate},
  pages     = {8262--8271},
  year      = {2024},
  month     = aug,
  note      = {Survey Track},
  doi       = {10.24963/ijcai.2024/913},
  url       = {https://doi.org/10.24963/ijcai.2024/913}
}

@inproceedings{yang2023safe,
  author    = {Yang, Wen-Chi and Marra, Giuseppe and Rens, Gavin and De Raedt, Luc},
  title     = {Safe Reinforcement Learning via Probabilistic Logic Shields},
  booktitle = {Proceedings of the Thirty-Second International Joint Conference on Artificial Intelligence, {IJCAI-23}},
  publisher = {International Joint Conferences on Artificial Intelligence Organization},
  editor    = {Elkind, Edith},
  pages     = {5739--5749},
  year      = {2023},
  month     = aug,
  note      = {Main Track},
  doi       = {10.24963/ijcai.2023/637},
  url       = {https://doi.org/10.24963/ijcai.2023/637}
}

\ifarxiv
    \clearpage
\appendix

\section{Definitions}

\begin{definition}[Induced probability measure]
Given an MDP $\mdp=(\aS,\aA,\trm)$, a causal policy
$q=(q_t)_{t\geq0}$, and an initial state $s\in\aS$, let
$h_t=(s_0,a_0,\ldots,s_t)$ denote the history before decision $t$. The
induced probability measure $\Prob_{q,s}$ is determined on finite cylinders by
\begin{multline}
    \Prob_{q,s}
    (S_0=s_0,A_0=a_0,\ldots,S_n=s_n,A_n=a_n)
    = \\
    \indi[s_0=s]
    \prod_{t=0}^{n}
        q_t(a_t\mid h_t)
    \prod_{t=0}^{n-1}
        \trm(s_t,a_t,s_{t+1}).
\end{multline}
We extend this measure to infinite traces by the usual cylinder-set
construction. A stationary Markov policy $\pol\colon\aS\to\distr(\aA)$ is
the special case $q_t(\cdot\mid h_t)=\pol(s_t)$.
\end{definition}

\section{Constructing a Hard Shield from a Safety Game}
\label{app:winning-region-shields}

The EMS framework takes an action mask as input and does not require it to be
constructed in any particular way. For completeness, this section gives the
classical finite-state construction used in the original gridworld study.
It is a common and important special case in which the mask is obtained from
the winning region of a safety game and consequently provides an almost-sure
invariance guarantee.

Let $\good\subseteq\aS$ be a set of safe states. For a policy $q$ and initial
state $\sinit$, consider the safety specification
\begin{equation}
\label{eq:safety-spec}
  \Prob_{q,\sinit}[\forall t\geq 0 \colon S_t\in \good]=1.
\end{equation}
The maximal region from which this can be guaranteed is obtained by the
viability iteration $\good_0\coloneqq \good$,
\begin{align}
\label{eq:viability}
    \good_{k+1}
    \coloneqq &
    \bigl\{
        s\in \good_k
        \mid
        \exists a\in\aA \colon
        \supp(\trm(s,a))\subseteq \good_k
    \bigr\},\\
    \good_\infty
    \coloneqq &
    \bigcap_{k\geq 0}\good_k .
\end{align}
Since $\aS$ is finite, the sequence stabilises and $\good_\infty$ is the
maximal winning region. Define the total, nonempty mask
\[
    \ssh(s)
    \coloneqq
    \begin{cases}
    \{a\in\aA\mid
      \supp(\trm(s,a))\subseteq\good_\infty\},
      &s\in\good_\infty,\\
    \aA,&s\notin\good_\infty.
    \end{cases}
\]
Thus $\ssh(s)$ contains exactly the actions that keep the next state inside
the invariant winning region almost surely when $s\in\good_\infty$; states
outside it are unreachable from $\good_\infty$ under a mask-respecting policy.
This procedure depends only on the transition support graph, not on its
numerical probabilities (\Cref{cor:support-only-mask}).

\begin{restatable}[Winning-region safety mask]{theorem}{thmSafetyMask}
\label{thm:safety-mask}
For a finite MDP $\mdp=(\aS,\aA,\trm)$ and safe set
$\good\subseteq\aS$: \\
(i) if $\sinit\notin\good_\infty$, then no policy can satisfy
\Cref{eq:safety-spec} from $\sinit$;\\
(ii) if $\sinit\in\good_\infty$, then every $q\in\Pi_\ssh$ satisfies
\Cref{eq:safety-spec} from $\sinit$;\\
(iii) if $q$ satisfies \Cref{eq:safety-spec} from $\sinit$, then after every
positive-probability history ending in $s$, its conditional action
distribution is supported on $\ssh(s)$.
\end{restatable}

The corresponding safety expert is uniform over the total mask $\ssh(s)$.
This construction instantiates
\Cref{eq:conditional-shield-certificate} with
$\Phi=\{\forall t\geq0:S_t\in\good\}$ and $\beta=1$. Other masks used by EMS
need not admit such a certificate.

\section{Proofs}

\paragraph{Inheritance of the underlying shield guarantee.}
\thmGuaranteeInheritance*
\begin{proof}
For every state $s$ and action $a\notin\ssh(s)$, the corresponding safety
expert has $\sse(s,a)=0$. Whenever the normalising constant in
\Cref{eq:ems-policy} is positive, the product-of-experts formula therefore
gives $\pol_{\emss}(s,a)=0$. Hence
\[
    \supp(\pol_{\emss}(s))\subseteq\ssh(s)
    \quad\text{for all }s,
    \qquad\text{so}\qquad
    \pol_{\emss}\in\Pi_\ssh .
\]
Applying \Cref{eq:conditional-shield-certificate} to
$q=\pol_{\emss}$ yields
$\Prob_{\pol_{\emss},\sinit}[\Phi]\geq\beta$. The argument uses neither the
values of the modulating expert on admitted actions nor the procedure by
which those values were obtained.
\end{proof}

\paragraph{Neutral modulating expert.}
\begin{lemma}
\label{lemma:neutral-deterministic-experts}
Fix a state $s$ with $\ssh(s)\neq\emptyset$ and let $\sse$ be uniform on
$\ssh(s)$.

\begin{enumerate}
    \item If $\eweight(s)=0$, or if $\emod(s,a)$ is constant over all
    $a\in\ssh(s)$, then $ \pol\star\emod^{\eweight}\star\sse =\pol_\ssh$ at state $s$
    \item If $\eweight(s)>0$ and $\emod(s)=\delta_{a_s}$ for some
    $a_s\in\ssh(s)$, then $\bigl(\pol\star\emod^{\eweight}\star\sse\bigr)(s)
        =
        \delta_{a_s}.$
\end{enumerate}
\end{lemma}

\begin{proof}
For the first claim, if $\eweight(s)=0$, then
$\emod(s,a)^{\eweight(s)}=1$ for every action with positive denominator.
Hence the product reduces to $\pol\star\sse$, which is precisely
$\pol_\ssh$. If instead $\emod(s,a)$ is constant on $\ssh(s)$, then this
constant factor appears in every admissible numerator and cancels in the
normalisation. Again the result is $\pol_\ssh$.

For the second claim, if $\emod(s)=\delta_{a_s}$ and $\eweight(s)>0$, then
$\emod(s,a)^{\eweight(s)}=0$ for every $a\neq a_s$ and is equal to $1$ for
$a=a_s$. Since $a_s\in\ssh(s)$, the only nonzero numerator in the product is
the one corresponding to $a_s$. After normalisation, the resulting
distribution is $\delta_{a_s}$.
\end{proof}

\paragraph{Support-only of safety mask.}

\begin{corollary}
\label{cor:support-only-mask}
Let $\mdp=(\aS,\aA,\trm)$ and $\mdp'=(\aS,\aA,\trm')$ be two finite MDPs
with the same transition supports, i.e.,
\[
    \supp(\trm(s,a))=\supp(\trm'(s,a))
    \qquad
    \text{for all } s\in\aS,\ a\in\aA .
\]
Then the viability iteration \eqref{eq:viability} produces the same sets
$\good_k$, the same maximal safe region $\good_\infty$, and the same total
mask $\ssh$ for $\mdp$ and $\mdp'$. Consequently, the safety-expert
$\sse$ depends only on the transition support graph, not on the numerical
transition probabilities.
\end{corollary}

\begin{proof}
The claim follows by induction on $k$. The initial set $\good_0=\good$ is the
same for both MDPs. If the sets $\good_k$ coincide, then for every state
$s$ and action $a$ the condition
\[
    \supp(\trm(s,a))\subseteq \good_k
\]
holds if and only if
\[
    \supp(\trm'(s,a))\subseteq \good_k
\]
holds, because the two transition kernels have the same supports. Hence the
successor sets $\good_{k+1}$ coincide. Therefore all iterates coincide, as do
their intersection $\good_\infty$ and the induced piecewise action map
$\ssh$.
The safety-expert is the uniform distribution over $\ssh(s)$, and therefore
also depends only on these supports.
\end{proof}

\paragraph{Viability set iteration.}
\thmSafetyMask*
\begin{proof}
The sequence $(\good_k)_{k\geq 0}$ defined in \Cref{eq:viability} is
monotonically decreasing, because $\good_{k+1}\subseteq\good_k$ for every
$k$. Since the state space $\aS$ is finite, the sequence stabilises after
finitely many steps. Hence there exists $N\in\NN$ such that
\[
    \good_N=\good_{N+1},
    \qquad
    \text{and therefore}
    \qquad
    \good_\infty=\good_N .
\]
At this fixed point, a state $s\in\good_\infty$ belongs to the safe region
precisely because there exists at least one action $a\in\aA$ such that
\[
    \supp(\trm(s,a))\subseteq\good_\infty .
\]
Thus $\ssh(s)$ is nonempty for every $s\in\good_\infty$.

We first prove the maximality property of $\good_\infty$. Let
$C\subseteq\good$ be any controlled invariant subset of $\good$, meaning
that for every $s\in C$ there exists an action $a_s\in\aA$ such that
\[
    \supp(\trm(s,a_s))\subseteq C .
\]
We claim that $C\subseteq\good_k$ for every $k\geq 0$. The claim holds for
$k=0$ because $C\subseteq\good=\good_0$. Suppose it holds for some $k$.
Then, for every $s\in C$, the action $a_s$ satisfies
\[
    \supp(\trm(s,a_s))
    \subseteq C
    \subseteq \good_k .
\]
Hence $s\in\good_{k+1}$ by the definition of the viability iteration.
Therefore $C\subseteq\good_{k+1}$. By induction,
$C\subseteq\good_k$ for all $k$, and consequently
\[
    C\subseteq\bigcap_{k\geq 0}\good_k=\good_\infty .
\]
Thus $\good_\infty$ is the largest controlled invariant subset of
$\good$.

We now prove the three claims.

First consider (ii). Assume that $\sinit\in\good_\infty$ and
$q\in\Pi_\ssh$. We show by induction that the process remains in
$\good_\infty$ almost surely.
At time $0$, this holds by assumption. Now suppose that
$S_t\in\good_\infty$. Conditional on every history ending in $S_t$, the
selected action lies in $\ssh(S_t)$ almost surely. By definition of $\ssh$,
this implies
\[
    \supp(\trm(S_t,A_t))\subseteq\good_\infty .
\]
Therefore $S_{t+1}\in\good_\infty$ almost surely. Induction gives
\[
    \Prob_{q,\sinit}
    [\forall t\geq 0\colon S_t\in\good_\infty]=1.
\]
Since $\good_\infty\subseteq\good$, this implies
\[
    \Prob_{q,\sinit}
    [\forall t\geq 0\colon S_t\in\good]=1,
\]
which is the safety specification.

We next prove (i) and (iii). Suppose that a policy $q$ satisfies the safety
specification from $\sinit$. Let
\[
    \mathcal R(q)
    \coloneqq
    \{s\in\aS
    \mid
    \Prob_{q,\sinit}[S_t=s]>0
    \text{ for some }t\geq 0\}
\]
be the set of states reachable under $q$ from $\sinit$. Since $q$ is safe,
no state outside $\good$ can be reached with positive probability. Hence
\[
    \mathcal R(q)\subseteq\good .
\]

We claim that $\mathcal R(q)$ is controlled invariant. Consider any
positive-probability history $h_t$ ending in $s\in\mathcal R(q)$ and any
action $a$ with $q_t(a\mid h_t)>0$. Every state $s'$ with
$\trm(s,a,s')>0$ is then also reached with positive probability. Thus
\[
    \supp(\trm(s,a))\subseteq\mathcal R(q).
\]
In particular, every reachable state admits an action that keeps the process
inside $\mathcal R(q)$, so $\mathcal R(q)$ is controlled invariant.

Thus $\mathcal R(q)$ is a controlled invariant subset of $\good$. By the
maximality property proved above,
\[
    \mathcal R(q)\subseteq\good_\infty .
\]
Since $\sinit\in\mathcal R(q)$, this implies that any safe policy must have
$\sinit\in\good_\infty$. Equivalently, if
$\sinit\notin\good_\infty$, no policy can satisfy the safety specification
from $\sinit$. This proves (i).

Finally, consider a positive-probability history $h_t$ ending in
$s\in\mathcal R(q)$ and let $a\in\aA$ satisfy $q_t(a\mid h_t)>0$. From the
preceding argument,
\[
    \supp(\trm(s,a))
    \subseteq
    \mathcal R(q)
    \subseteq
    \good_\infty .
\]
Therefore $a\in\ssh(s)$. Hence every action used with positive probability
after a reachable history belongs to $\ssh(s)$. This proves (iii).
\end{proof}

\paragraph{PoE expressivity.}
\LemExpressivity*
\begin{proof}
Fix a state $s\in\aS$ and abbreviate $ \alpha \coloneqq \eweight(s)$ and $  A_s \coloneqq \ssh(s).$
By assumption, $\alpha>0$. Since the safety-expert is the uniform
distribution over the admissible action set, we have
$\sse(s,a)>0$ exactly for actions $a\in A_s$, and
$\sse(s,a)=0$ for actions outside $A_s$.

We first prove necessity. Suppose that a distribution $q$ is represented by
some modulating-expert $\emod(s)\in\distr(\aA)$, that is,
\[
    q
    =
    \pol(s)\star \emod(s)^{\alpha}\star\sse(s).
\]
Writing out the product-of-experts expression, for every $a\in\aA$,
\[
    q(a)
    =
    \frac{
        \pol(s,a)\emod(s,a)^{\alpha}\sse(s,a)
    }{
        \sum_{b\in\aA}
        \pol(s,b)\emod(s,b)^{\alpha}\sse(s,b)
    } .
\]
Hence, whenever $q(a)>0$, the numerator must be strictly positive. This is
only possible if $\pol(s,a)>0$ and $\sse(s,a)>0$. Since
$\sse(s,a)>0$ exactly on $\ssh(s)$, we obtain
\[
    q(a)>0
    \quad\Longrightarrow\quad
    a\in\supp(\pol(s))\cap\ssh(s).
\]
Therefore
\[
    \supp(q)\subseteq\supp(\pol(s))\cap\ssh(s),
\]
which proves the necessity of the support condition.

We now prove sufficiency. Suppose that
\[
    \supp(q)\subseteq\supp(\pol(s))\cap\ssh(s).
\]
Let $B\coloneqq\supp(q)$. Since $q$ is a probability distribution, $B$ is
nonempty. Moreover, for every $a\in B$ we have $\pol(s,a)>0$ and
$a\in\ssh(s)$. Define
\[
    r_a
    \coloneqq
    \left(\frac{q(a)}{\pol(s,a)}\right)^{1/\alpha}
    \qquad
    \text{for }a\in B,
\]
and let
\[
    R\coloneqq\sum_{b\in B}r_b .
\]
Now define a modulating-expert at state $s$ by
\[
    \emod(s,a)
    \coloneqq
    \begin{cases}
        r_a/R, & a\in B,\\
        0, & a\notin B.
    \end{cases}
\]
This is a probability distribution over $\aA$. For every $a\in B$, we have
\begin{multline}
    \pol(s,a)\emod(s,a)^\alpha\sse(s,a)
    = \\
    \pol(s,a)
    \left(\frac{r_a}{R}\right)^\alpha
    \sse(s,a)
    =
    R^{-\alpha}q(a)\sse(s,a).
\end{multline}
Since $\sse(s,\cdot)$ is uniform on $\ssh(s)$, the factor
$\sse(s,a)$ is constant over all $a\in B\subseteq\ssh(s)$. Thus the
unnormalised product is a constant multiple of $q(a)$ on $B$, and is zero
outside $B$. Normalising therefore yields exactly $q$.

This proves that the support condition is also sufficient. In particular,
if $\pol(s,a)>0$ for every $a\in\ssh(s)$, then every distribution supported
on $\ssh(s)$ satisfies the support condition and is representable by a
suitable modulating-expert.
\end{proof}

\paragraph{Reduction to admissible policy optimisation.}
\begin{corollary}
\label{cor:ems-policy-reduction}
Assume that the safety-expert $\sse$ is the
uniform distribution over the nonempty action mask $\ssh$, that
\Cref{ass:full-support-policy} holds, and that $\eweight(s)>0$ for every
$s\in\aS$. Then the optimisation over modulating-experts is
equivalent to the optimisation over shielded policies
$\eta$ with $\eta(s)\in\Delta_\ssh(s)$ for all $s\in\aS$.
In particular,
\begin{multline}
    \inf_{\emod\colon\aS\to\distr(\aA)}
    \inter_{\pol,\sinit}\bigl((\sse,\emod,\eweight);\dist,\gamma\bigr)
    = \\
    \inf_{\eta\colon \eta(s)\in\Delta_\ssh(s)}
    \mathbb{E}_{\eta,\sinit}
    \left[
        \sum_{t=0}^{\infty}
        \gamma^t
        \dist\bigl(\pol(S_t),\eta(S_t)\bigr)
    \right].
\end{multline}
Moreover, the two problems have the same induced optimal shielded policies.

If $\eweight(s)=0$ at some state, the same statement holds after
replacing $\Delta_\ssh(s)$ at that state by the singleton
$\{\pol_\ssh(s)\}$.
\end{corollary}

\begin{proof}
Fix $s\in\aS$. For every modulating-expert $\emod$, the induced
policy
\[
    \eta_\emod(s)
    =
    \pol(s)\star \emod(s)^{\eweight(s)}\star\sse(s)
\]
is supported on $\ssh(s)$, because $\sse(s,a)=0$ for every
$a\notin\ssh(s)$. Hence every EMS shield induces a feasible policy
$\eta_\emod(s)\in\Delta_\ssh(s)$.

Conversely, let $\eta$ be any policy with
$\eta(s)\in\Delta_\ssh(s)$ for all $s\in\aS$. Since
$\pol(s,a)>0$ for every $a\in\aA$ by \Cref{ass:full-support-policy}, and
since $\eweight(s)>0$, \Cref{lem:expressivity} gives a modulating-expert
$\emod(s)$ such that
\[
    \eta(s)
    =
    \pol(s)\star \emod(s)^{\eweight(s)}\star\sse(s).
\]
Thus every feasible admissible policy can be realised by an EMS shield. Since the
trajectory law and the stage cost depend only on the induced shielded policy,
the two optimisation problems have the same feasible induced policies and
therefore the same value and the same induced optimisers.

If $\eweight(s)=0$, then the factor $\emod(s)^{\eweight(s)}$ is constant on
the support of the safety mask, so the induced policy is fixed to
$\pol_\ssh(s)$. Hence the feasible set at such a state is the singleton
$\{\pol_\ssh(s)\}$.
\end{proof}

\paragraph{Value iteration.}
\thmBellmanExact*
\begin{proof}
We solve the discounted control problem on the full state space.
Let $\mathcal V$ be the vector space of real-valued
functions on $\aS$, equipped with the supremum norm
\[
    \|V\|_\infty
    \coloneqq
    \max_{s\in\aS}|V(s)|.
\]
Define the Bellman operator $\mathcal B\colon\mathcal V\to\mathcal V$ by
\begin{equation}
\begin{split}
    (\mathcal B V)(s)
    &=
    \min_{q\in\Delta_\ssh(s)}
    \Bigl\{
        \dist(\pol(s),q) \\
        &\quad +
        \gamma
        \sum_{a\in\aA}q(a)
        \sum_{s'\in\aS}
        \trm(s,a,s')V(s')
    \Bigr\}
\end{split}
\end{equation}
for every $s\in\aS$.

For each $s\in\aS$, the feasible set $\Delta_\ssh(s)$ is a
nonempty compact simplex. By \Cref{ass:regularity}, the map
$q\mapsto\dist(\pol(s),q)$ is continuous and bounded on this simplex, and
the continuation term is linear in $q$. Hence the displayed minimum is
attained.

We first show that $\mathcal B$ is a contraction. Let $U,V\in\mathcal V$.
Using $|\min f-\min g|\leq \sup |f-g|$, for every $s\in\aS$,
\begin{multline*}
    |(\mathcal B V)(s)-(\mathcal B U)(s)| \leq \\
    \leq
    \sup_{q\in\Delta_\ssh(s)}
    \gamma
    \left|
        \sum_{a\in\aA}q(a)
        \sum_{s'\in\aS}
        \trm(s,a,s')
        \bigl(V(s')-U(s')\bigr)
    \right| \\
    \leq
    \gamma \|V-U\|_\infty
    \sup_{q\in\Delta_\ssh(s)}
        \sum_{a\in\aA}q(a)
        \sum_{s'\in\aS}\trm(s,a,s') .
\end{multline*}
Since $\trm(s,a)$ is a probability distribution, we have
\[
    \sum_{s'\in\aS}\trm(s,a,s')=1
    \qquad\text{for every }a\in\aA .
\]
Therefore
\[
    |(\mathcal B V)(s)-(\mathcal B U)(s)|
    \leq
    \gamma\|V-U\|_\infty .
\]
Taking the maximum over $s\in\aS$ gives
\[
    \|\mathcal B V-\mathcal B U\|_\infty
    \leq
    \gamma\|V-U\|_\infty .
\]
Because $\gamma<1$, Banach's fixed-point theorem implies that
$\mathcal B$ has a unique fixed point $V^\star$, and that value iteration
$V_{n+1}=\mathcal B V_n$ converges uniformly to $V^\star$ from any initial
$V_0\in\mathcal V$.

It remains to identify this fixed point with the optimal value function.
Let $\eta$ be any stationary shielded policy satisfying
$\eta(s)\in\Delta_\ssh(s)$ for all $s\in\aS$. Define
\begin{multline*}
    (\mathcal B_\eta V)(s)
    =
    \dist(\pol(s),\eta(s))
    + \\
    \gamma
    \sum_{a\in\aA}\eta(s,a)
    \sum_{s'\in\aS}
    \trm(s,a,s')V(s') .
\end{multline*}
The same argument shows that $\mathcal B_\eta$ is a $\gamma$-contraction.
Its unique fixed point $V^\eta$ satisfies
\[
    V^\eta(s)
    =
    \mathbb E_{\eta,s}
    \left[
        \sum_{t=0}^{\infty}
        \gamma^t
        \dist\bigl(\pol(S_t),\eta(S_t)\bigr)
    \right].
\]
The identity follows by unrolling the fixed-point equation; the discounted
tail vanishes because the stage cost is bounded and $\gamma<1$.

Since $\mathcal B$ minimises over all feasible distributions,
\[
    \mathcal B V\leq \mathcal B_\eta V
    \qquad
    \text{pointwise for every }V\in\mathcal V .
\]
By the standard comparison argument for monotone contractions, this implies
\[
    V^\star\leq V^\eta
    \qquad
    \text{pointwise}
\]
for every stationary feasible policy $\eta$.

Finally, since the minimum in the Bellman equation is attained at every
state, choose for each $s\in\aS$ a minimiser
$\eta^\star(s)\in\Delta_\ssh(s)$ such that
\begin{multline*}
    V^\star(s)
    =
    \dist(\pol(s),\eta^\star(s))
    + \\
    \gamma
    \sum_{a\in\aA}\eta^\star(s,a)
    \sum_{s'\in\aS}
    \trm(s,a,s')V^\star(s').
\end{multline*}
Equivalently, $V^\star=\mathcal B_{\eta^\star}V^\star$. By uniqueness of
the fixed point of $\mathcal B_{\eta^\star}$, we obtain
$V^{\eta^\star}=V^\star$. Hence $\eta^\star$ is optimal. Since
$\aS$ is finite, any state-wise choice of minimiser is measurable.
\end{proof}

\paragraph{Common statistical distances.}
\begin{lemma}[Common choices of $\dist$]
\label{lem:common-divergences}
Fix $s\in\aS$, write $\mu\coloneqq\pol(s)$, and let
$V\colon\aS\to\RN$ be arbitrary. Define
\[
    C_V(s,a)
    \coloneqq
    \sum_{s'\in\aS}\trm(s,a,s')V(s').
\]
Then the state-wise inner problem
\[
    \min_{q\in\Delta_\ssh(s)}
    \left\{
        \dist(\mu,q)
        +
        \gamma
        \sum_{a\in\aA}q(a)C_V(s,a)
    \right\}
\]
has the following forms.
\begin{enumerate}
    \item If $\dist(\mu,q)=\|\mu-q\|_1$, then the inner problem is
    equivalent to a linear programme.
    \item If $\dist(\mu,q)=\TV(\mu,q)\coloneqq\frac12\|\mu-q\|_1$, then the
    inner problem is again equivalent to a linear programme.
    \item If $\dist(\mu,q)=\|\mu-q\|_2^2$, then the inner problem is a
    strictly convex quadratic programme.
    \item If
    \[
        \dist(\mu,q)=H^2(\mu,q)
        \coloneqq
        \frac12\sum_{a\in\aA}
        \bigl(\sqrt{\mu(a)}-\sqrt{q(a)}\bigr)^2 ,
    \]
    then the inner problem is a convex optimisation problem.
    \item Let $f\colon[0,\infty)\to\RN\cup\{\infty\}$ be convex. Then
    $q\mapsto D_f(q\|\mu)$ is convex on its effective domain. Moreover, if
    $\nu\in\distr(\aA)$ is fixed with $\supp(\nu)\subseteq\ssh(s)$, then
    $q\mapsto D_f(\nu\|q)$ is convex on its effective domain. Consequently,
    the inner problem is convex for these $f$-divergence choices.
\end{enumerate}
\end{lemma}

\begin{proof}
The continuation term
\[
    q\mapsto
    \gamma\sum_{a\in\aA}q(a)C_V(s,a)
\]
is linear in $q$. Therefore, in each case, the structure of the inner
problem is determined by the discrepancy term.

For the $L_1$ distance, introduce auxiliary variables $u(a)\geq 0$ for
each $a\in\aA$ and impose the linear constraints
\[
    -u(a)\leq q(a)-\mu(a)\leq u(a)
    \qquad
    \text{for all }a\in\aA .
\]
For fixed $q$, the smallest feasible value of $u(a)$ is
$|q(a)-\mu(a)|$. Hence
\begin{multline*}
    \|\mu-q\|_1
    =
    \min_{u\geq 0}
    \Bigg\{
        \sum_{a\in\aA}u(a)
        \ \Bigg| \\
        -u(a)\leq q(a)-\mu(a)\leq u(a)
        \text{ for all }a\in\aA
    \Bigg\}.
\end{multline*}
Substituting this expression into the inner problem yields a linear
objective and linear constraints in $(q,u)$. Thus the inner problem is a
linear programme. Total variation distance differs from the $L_1$ distance
only by the positive constant factor $1/2$, so the same argument applies.

For the squared Euclidean distance,
\[
    \|\mu-q\|_2^2
    =
    \sum_{a\in\aA}(q(a)-\mu(a))^2 .
\]
This is a strictly convex quadratic function of $q$. Since the continuation
term is linear and the feasible set is a simplex, the resulting inner
problem is a strictly convex quadratic programme.

For the squared Hellinger distance, we expand
\begin{align*}
    H^2(\mu,q)
    &=
    \frac12\sum_{a\in\aA}
    \bigl(\sqrt{\mu(a)}-\sqrt{q(a)}\bigr)^2 \\
    &=
    \frac12\sum_{a\in\aA}\mu(a)
    +
    \frac12\sum_{a\in\aA}q(a) \\
    &\quad {}-
    \sum_{a\in\aA}\sqrt{\mu(a)}\sqrt{q(a)} .
\end{align*}
Since both $\mu$ and $q$ are probability distributions, the first two sums
are constant in $q$. Thus, up to an additive constant,
\[
    H^2(\mu,q)
    =
    -
    \sum_{a\in\aA}\sqrt{\mu(a)}\sqrt{q(a)} .
\]
For each action $a$, the map $q(a)\mapsto\sqrt{q(a)}$ is concave on
$\RN_{\geq 0}$. Multiplying by the nonnegative constant
$\sqrt{\mu(a)}$ preserves concavity, and multiplying by $-1$ gives a convex
function. Summing over actions proves that $q\mapsto H^2(\mu,q)$ is
convex. Adding the linear continuation term preserves convexity.

It remains to consider the $f$-divergences. For $D_f(q\|\mu)$, the
action-wise term is
\[
    q(a)\mapsto
    \mu(a)f\!\left(\frac{q(a)}{\mu(a)}\right).
\]
If $\mu(a)>0$, this is convex in $q(a)$ because it is a convex function
composed with an affine map and multiplied by a positive constant. If
$\mu(a)=0$, we use the standard lower-semicontinuous convention: the term
is finite only when $q(a)=0$, and is $+\infty$ otherwise. This again gives
a convex effective-domain constraint. Summing over actions proves that
$q\mapsto D_f(q\|\mu)$ is convex on its effective domain.

For $D_f(\nu\|q)$, we use the perspective transform. The map
\[
    (u,v)\mapsto v f(u/v)
\]
is convex on $v>0$, with its standard lower-semicontinuous extension at
$v=0$. Fixing $u=\nu(a)$ gives convexity of
\[
    q(a)\mapsto
    q(a)f\!\left(\frac{\nu(a)}{q(a)}\right)
\]
on its effective domain. Summing over actions proves that
$q\mapsto D_f(\nu\|q)$ is convex. Again, adding the linear continuation
term preserves convexity.
\end{proof}

\paragraph{Reverse KL divergence}

\reverseKL*
\begin{proof}
Write $\mu\coloneqq\pol(s)$ and
\[
    S_+
    \coloneqq
    \{a\in\ssh(s)\mid \mu(a)>0\}.
\]
By assumption, $S_+$ is nonempty. Since $q\in\Delta_\ssh(s)$, every
feasible distribution is supported on $\ssh(s)$. Moreover, if
$q(a)>0$ while $\mu(a)=0$, then
$\KL(q\|\mu)=+\infty$. Hence every finite-valued minimiser must assign zero
probability to actions in $\ssh(s)\setminus S_+$. We may therefore restrict
attention to distributions supported on $S_+$.

On this reduced support, the problem becomes
\[
    \min_{\substack{q(a)\geq 0\\ \sum_{a\in S_+}q(a)=1}}
    \sum_{a\in S_+}
    q(a)\log\frac{q(a)}{\mu(a)}
    +
    \gamma
    \sum_{a\in S_+}
    q(a)C_V(s,a).
\]
The objective is strictly convex in $q$, because
$q\mapsto q\log q$ is strictly convex on $(0,\infty)$ and the remaining
terms are linear. Thus any critical point satisfying the simplex constraint
is the unique minimiser.

Introduce a Lagrange multiplier $\lambda\in\RN$ for the normalisation
constraint. The Lagrangian is
\begin{multline}
    \mathcal L(q,\lambda)
    =
    \sum_{a\in S_+}
    q(a)\log\frac{q(a)}{\mu(a)}
    + \\ +
    \gamma
    \sum_{a\in S_+}
    q(a)C_V(s,a)
    +
    \lambda
    \left(
        \sum_{a\in S_+}q(a)-1
    \right).
\end{multline}
Differentiating with respect to $q(a)$ gives
\[
    \frac{\partial\mathcal L}{\partial q(a)}
    =
    \log\frac{q(a)}{\mu(a)}
    +
    1
    +
    \gamma C_V(s,a)
    +
    \lambda .
\]
At an optimum this derivative must vanish for every $a\in S_+$, and hence
\[
    \log\frac{q(a)}{\mu(a)}
    =
    -1-\lambda-\gamma C_V(s,a).
\]
Exponentiating yields
\[
    q(a)
    =
    \mu(a)\exp(-1-\lambda)
    \exp\!\bigl(-\gamma C_V(s,a)\bigr).
\]
Thus the minimiser is proportional to
$\mu(a)\exp(-\gamma C_V(s,a))$ on $S_+$. Enforcing
$\sum_{a\in S_+}q(a)=1$ gives
\[
    q(a)
    =
    \frac{
        \mu(a)\exp\!\bigl(-\gamma C_V(s,a)\bigr)
    }{
        \sum_{b\in S_+}
        \mu(b)\exp\!\bigl(-\gamma C_V(s,b)\bigr)
    } .
\]
Extending this distribution by zero outside $\ssh(s)$ gives exactly the
displayed formula. Uniqueness follows from strict convexity.
\end{proof}

\paragraph{Reverse-KL optimum is EMS shield}
\begin{corollary}
\label{cor:kl-optimum-is-ems}
Assume \Cref{ass:full-support-policy} and let $\eweight(s)>0$ for every
$s\in\aS$. Let $V^\star$ be the optimal value function for the
reverse-KL instance, and define
\[
    C_{V^\star}(s,a)
    \coloneqq
    \sum_{s'\in\aS}\trm(s,a,s')V^\star(s').
\]
Then the reverse-KL Bellman minimiser
\[
    q^\star(s,a)
    =
    \frac{
        \indi[a\in\ssh(s)]\pol(s,a)
        \exp\!\bigl(-\gamma C_{V^\star}(s,a)\bigr)
    }{
        \sum_{b\in\aA}
        \indi[b\in\ssh(s)]\pol(s,b)
        \exp\!\bigl(-\gamma C_{V^\star}(s,b)\bigr)
    }
\]
is induced by an EMS shield. One representing modulating expert is obtained
by choosing, for $a\in\ssh(s)$,
\[
    \emod^\star(s,a)
    \propto
    \exp\!\left(
        -\frac{\gamma C_{V^\star}(s,a)}{\eweight(s)}
    \right),
\]
with arbitrary values outside $\ssh(s)$.
\end{corollary}

\begin{proof}
For $a\in\ssh(s)$, define an unnormalised expert
\[
    \widetilde{\emod}^\star(s,a)
    =
    \exp\!\left(
        -\frac{\gamma C_{V^\star}(s,a)}{\eweight(s)}
    \right),
\]
and choose arbitrary nonnegative values outside $\ssh(s)$ before normalising
over $\aA$. The normalising constant of $\emod^\star(s)$ cancels in the
product-of-experts expression. Therefore, on the admissible support,
\[
    \pol(s,a)\emod^\star(s,a)^{\eweight(s)}\sse(s,a)
    \propto
    \pol(s,a)
    \exp\!\bigl(-\gamma C_{V^\star}(s,a)\bigr).
\]
For $a\notin\ssh(s)$, the safety expert satisfies $\sse(s,a)=0$, so the
product assigns zero mass. Normalising over actions gives exactly
$q^\star(s)$. Hence the reverse-KL optimum is realised by an EMS shield.
\end{proof}

\paragraph{Forward KL.}
\begin{lemma}
\label{lem:forward-kl-root}
Fix $s\in\aS$ and a value estimate $V\colon\aS\to\RN$. Let
\[
    C_V(s,a)
    \coloneqq
    \sum_{s'\in\aS}\trm(s,a,s')V(s')
\]
and let $\mu\coloneqq\pol_\ssh(s)$. Under
\Cref{ass:full-support-policy}, $\mu(a)>0$ for every $a\in\ssh(s)$.
Consider the inner problem
\[
    \min_{q\in\Delta_\ssh(s)}
    \left\{
        \KL(\mu\|q)
        +
        \gamma\sum_{a\in\aA}q(a)C_V(s,a)
    \right\}.
\]
It has a unique minimiser. This minimiser is given by
\[
    q^\star(a)
    =
    \begin{cases}
    \displaystyle
    \frac{\mu(a)}
    {\lambda^\star+\gamma C_V(s,a)}
    & \text{if } a\in\ssh(s),\\[2ex]
    0
    & \text{otherwise,}
    \end{cases}
\]
where $\lambda^\star$ is the unique real number satisfying
\[
    \sum_{a\in\ssh(s)}
    \frac{\mu(a)}
    {\lambda^\star+\gamma C_V(s,a)}
    =
    1,
    \quad
    \lambda^\star>-\gamma\min_{a\in\ssh(s)}C_V(s,a).
\]
Thus the forward-KL Bellman subproblem reduces to a one-dimensional root
problem.
\end{lemma}

\begin{proof}
Since $q\in\Delta_\ssh(s)$, all mass is assigned to actions in $\ssh(s)$.
Moreover, because $\mu(a)>0$ for all $a\in\ssh(s)$, the term
$\KL(\mu\|q)$ is finite only when $q(a)>0$ for every $a\in\ssh(s)$.
Thus the optimum lies in the relative interior of the simplex.

The objective is strictly convex on this relative interior: the map
$q\mapsto\KL(\mu\|q)$ is strictly convex whenever $\mu$ has full support on
$\ssh(s)$, and the continuation term is linear. Hence any KKT point is the
unique minimiser.

Introduce a Lagrange multiplier $\lambda$ for the constraint
$\sum_{a\in\ssh(s)}q(a)=1$. The Lagrangian is
\begin{multline}
    \mathcal L(q,\lambda)
    =
    \sum_{a\in\ssh(s)}
        \mu(a)\log\frac{\mu(a)}{q(a)}
    + \\
    + \gamma\sum_{a\in\ssh(s)}q(a)C_V(s,a)
    +
    \lambda\left(\sum_{a\in\ssh(s)}q(a)-1\right).
\end{multline}
For every $a\in\ssh(s)$, stationarity gives
\[
    \frac{\partial \mathcal L}{\partial q(a)}
    =
    -\frac{\mu(a)}{q(a)}
    +
    \gamma C_V(s,a)
    +
    \lambda
    =
    0 .
\]
Therefore
\[
    q(a)
    =
    \frac{\mu(a)}
    {\lambda+\gamma C_V(s,a)} .
\]
The denominator must be positive for every $a\in\ssh(s)$, so
$\lambda>-\gamma\min_{a\in\ssh(s)}C_V(s,a)$. Enforcing normalisation gives
the scalar equation
\[
    \sum_{a\in\ssh(s)}
    \frac{\mu(a)}
    {\lambda+\gamma C_V(s,a)}
    =
    1 .
\]
The left-hand side is continuous and strictly decreasing on its domain,
diverges to $+\infty$ at the left boundary, and converges to $0$ as
$\lambda\to\infty$. Hence there is a unique solution
$\lambda^\star$, and the corresponding $q^\star$ is the unique minimiser.
\end{proof}

\paragraph{Guarantee preservation during online learning.}
\lemOnlineSafety*
\begin{proof}
Fix an arbitrary parameter value $\theta\in\Theta$ and a state
$s\in\aS$. By assumption, the normalising constant in
\Cref{eq:parametric-ems-policy} is positive, so $\eta_\theta(s)$ is a
well-defined probability distribution over $\aA$.

If $a\notin\ssh(s)$, then the safety-expert assigns zero probability to
$a$, that is, $\sse(s,a)=0$. By the product-of-experts definition of
$\eta_\theta$, this implies
\[
    \eta_\theta(s,a)=0 .
\]
Therefore
\[
    \supp(\eta_\theta(s))\subseteq\ssh(s),
    \quad
    \text{or equivalently}
    \quad
    \eta_\theta(s)\in\Delta_\ssh(s).
\]

Thus $\eta_\theta\in\Pi_\ssh$, and
the argument holds for every parameter value. If the learning rule selects
$\theta_t$ from the observed history before decision $t$, its conditional
action distribution is still $\eta_{\theta_t}(s)$ and is supported on
$\ssh(s)$. Denote the resulting history-dependent policy by
$\eta^{\mathrm{ad}}$; it belongs to $\Pi_\ssh$. Applying
\Cref{eq:conditional-shield-certificate} yields the claimed bound. Thus
learning can change only the relative probabilities of admissible actions; it
never samples actions outside the hard mask.
\end{proof}

\paragraph{Policy-gradient identity for EMS learning}
\begin{lemma}
\label{lem:ems-policy-gradient}
Assume that $\emod_\theta$ is positive and continuously differentiable on
the admissible support, that the normalising constant in
\eqref{eq:parametric-ems-policy} is positive, and that
$c_\theta(s)=\dist(\pol(s),\eta_\theta(s))$ is continuously differentiable
in $\theta$. Assume moreover that $c_\theta$, $\nabla c_\theta$, and
$\nabla\log\eta_\theta(s,a)$ are uniformly bounded on their domains. Then
\begin{multline*}
    \nabla J(\theta)
    = \\
    \mathbb{E}_{\eta_\theta,\sinit}
    \left[
        \sum_{t=0}^{\infty}\gamma^t\nabla c_\theta(S_t)
        +
        \sum_{t=0}^{\infty}\gamma^t
        G_t^\theta
        \nabla\log \eta_\theta(S_t,A_t)
    \right],
\end{multline*}
where
\[
    G_t^\theta
    \coloneqq
    \sum_{k=0}^{\infty}\gamma^k c_\theta(S_{t+k}).
\]
\end{lemma}

\begin{proof}
First consider a finite horizon $T$ and define
\[
    J_T(\theta)
    =
    \mathbb{E}_{\eta_\theta,\sinit}
    \left[
        \sum_{t=0}^{T}\gamma^t c_\theta(S_t)
    \right].
\]
For a trajectory
$\tau=(s_0,a_0,\ldots,s_T,a_T)$, the transition probabilities do not depend
on $\theta$, so the score of the trajectory distribution is
\[
    \nabla\log p_\theta(\tau)
    =
    \sum_{j=0}^{T}
    \nabla\log\eta_\theta(s_j,a_j).
\]
Using the likelihood-ratio identity and differentiating the explicit cost
dependence gives
\begin{multline}
    \nabla J_T(\theta)
    =
    \mathbb{E}_{\eta_\theta,\sinit}
    \Bigg[
        \sum_{t=0}^{T}\gamma^t\nabla c_\theta(S_t)
        + \\
        \left(\sum_{t=0}^{T}\gamma^t c_\theta(S_t)\right)
        \left(\sum_{j=0}^{T}
        \nabla\log\eta_\theta(S_j,A_j)\right)
    \Bigg].
\end{multline}
The second term can be rearranged by assigning to the score at time $j$ only
the future costs affected by the action at time $j$:

\begin{multline}
    \mathbb{E}
    \left[
        \left(\sum_{t=0}^{T}\gamma^t c_\theta(S_t)\right)
        \nabla\log\eta_\theta(S_j,A_j)
    \right]
    = \\
    \mathbb{E}
    \left[
        \left(\sum_{t=j}^{T}\gamma^t c_\theta(S_t)\right)
        \nabla\log\eta_\theta(S_j,A_j)
    \right],
\end{multline}
because past costs are measurable before $A_j$ is sampled and
\begin{multline*}
    \mathbb{E}\bigl[
        \nabla\log\eta_\theta(S_j,A_j)
        \mid S_j
    \bigr] \\
    =
    \sum_a \eta_\theta(S_j,a)\nabla\log\eta_\theta(S_j,a)
    =
    0 .
\end{multline*}
Thus
\begin{multline}
    \nabla J_T(\theta)
    =
    \mathbb{E}_{\eta_\theta,\sinit}
    \bigg[
        \sum_{t=0}^{T}\gamma^t\nabla c_\theta(S_t)
        + \\
        \sum_{j=0}^{T}\gamma^j
        G_{j,T}^\theta
        \nabla\log\eta_\theta(S_j,A_j)
    \bigg],
\end{multline}
where
\[
    G_{j,T}^\theta
    =
    \sum_{k=0}^{T-j}\gamma^k c_\theta(S_{j+k}).
\]
The stated infinite-horizon identity follows by taking $T\to\infty$.
The boundedness assumptions and $\gamma<1$ justify exchanging the limit and
gradient by dominated convergence.
\end{proof}

\paragraph{Score of the product-of-experts policy.}
\begin{lemma}
\label{lem:ems-score}
Assume that $\emod_\theta$ is positive and differentiable on the admissible
support and that the normalising constant in
\eqref{eq:parametric-ems-policy} is positive. Then, for every admissible
action $a$ with $\eta_\theta(s,a)>0$,

\begin{multline}
    \nabla\log \eta_\theta(s,a)
    = \\
    \eweight(s)
    \left(
        \nabla\log \emod_\theta(s,a)
        -
        \sum_{b\in\aA}\eta_\theta(s,b)
        \nabla\log \emod_\theta(s,b)
    \right).
\end{multline}

\end{lemma}

\begin{proof}
Write
\[
    Z_\theta(s)
    =
    \sum_{b\in\aA}
    \pol(s,b)\emod_\theta(s,b)^{\eweight(s)}\sse(s,b).
\]
For every action $a$ with $\eta_\theta(s,a)>0$,
\begin{multline}
    \log \eta_\theta(s,a)
    =
    \log\pol(s,a)
    + \\
    \eweight(s)\log\emod_\theta(s,a)
    +
    \log\sse(s,a)
    -
    \log Z_\theta(s).
\end{multline}
Only the modulating expert depends on $\theta$, hence
\[
    \nabla\log \eta_\theta(s,a)
    =
    \eweight(s)\nabla\log\emod_\theta(s,a)
    -
    \nabla\log Z_\theta(s).
\]
Moreover,
\begin{multline*}
    \nabla Z_\theta(s)
    = \\
    \sum_{b\in\aA}
    \pol(s,b)\sse(s,b)
    \eweight(s)\emod_\theta(s,b)^{\eweight(s)}
    \nabla\log\emod_\theta(s,b).
\end{multline*}
Dividing by $Z_\theta(s)$ gives
\[
    \nabla\log Z_\theta(s)
    =
    \eweight(s)
    \sum_{b\in\aA}
    \eta_\theta(s,b)
    \nabla\log\emod_\theta(s,b).
\]
Substituting this into the previous display proves the claim.
\end{proof}

\paragraph{Online optimisation convergence.}
\begin{restatable}[Convergence to stationary points]{theorem}{thmOnlineOptimization}
\label{thm:online-convergence}
Assume that $\Theta$ is compact and convex, that the normalising constant
in \Cref{eq:parametric-ems-policy} is positive for every
$s\in\aS$ and $\theta\in\Theta$, and that $J$ is continuously
differentiable with Lipschitz gradient. Consider projected stochastic
gradient descent
\[
    \theta_{k+1}
    =
    \proj_\Theta(\theta_k-\alpha_k\widehat g_k),
\]
where $\widehat g_k$ is an unbiased estimator of
\Cref{eq:data-driven-gradient} with uniformly bounded second moment. If
$\sum_k\alpha_k=\infty$ and $\sum_k\alpha_k^2<\infty$, then the projected
gradient mapping converges to zero almost surely. In particular, every
limit point is a stationary point of \Cref{eq:data-driven-objective}.
\end{restatable}

\begin{proof}
Let $(\mathcal F_k)_{k\geq 0}$ be the natural filtration generated by the
iterates and the stochastic gradient estimates up to time $k$. Write the
gradient estimator as
\[
    \widehat g_k
    =
    \nabla J(\theta_k)+\xi_{k+1},
\]
where $\xi_{k+1}$ is the estimation error. By the unbiasedness assumption,
\[
    \mathbb E[\xi_{k+1}\mid\mathcal F_k]=0 .
\]
Thus $(\xi_{k+1})_{k\geq 0}$ is a martingale-difference noise sequence.

Since $\Theta$ is compact and $\nabla J$ is continuous, the gradient
$\nabla J$ is bounded on $\Theta$. Together with the assumed uniformly
bounded second moment of $\widehat g_k$, this implies that there exists a
constant $C<\infty$ such that
\[
    \mathbb E[\|\xi_{k+1}\|^2\mid\mathcal F_k]\leq C
\]
for all $k$.

For a fixed parameter $\eta>0$, define the projected gradient mapping
\[
    G_\eta(\theta)
    \coloneqq
    \frac{1}{\eta}
    \left(
        \theta-
        \proj_\Theta(\theta-\eta\nabla J(\theta))
    \right).
\]
The zeros of $G_\eta$ are precisely the constrained stationary points of
the optimisation problem over $\Theta$. Indeed,
\[
    G_\eta(\theta)=0
\]
if and only if
\[
    \theta=\proj_\Theta(\theta-\eta\nabla J(\theta)),
\]
which is equivalent to the first-order variational inequality
\[
    \langle \nabla J(\theta),\theta'-\theta\rangle\geq 0
    \qquad
    \text{for all }\theta'\in\Theta.
\]
Equivalently,
\[
    0\in\nabla J(\theta)+N_\Theta(\theta),
\]
where $N_\Theta(\theta)$ denotes the normal cone of the closed convex set
$\Theta$ at $\theta$.

The recursion
\[
    \theta_{k+1}
    =
    \proj_\Theta(\theta_k-\alpha_k\widehat g_k)
\]
is the standard projected Robbins--Monro recursion for minimising the
continuously differentiable function $J$ over the compact convex set
$\Theta$. Because
\[
    \sum_k\alpha_k=\infty,
    \qquad
    \sum_k\alpha_k^2<\infty,
\]
and because the martingale noise has uniformly bounded conditional second
moment, the accumulated noise
\[
    \sum_k\alpha_k\xi_{k+1}
\]
converges almost surely. Consequently, the stochastic recursion has the
same asymptotic limit sets as the projected gradient flow
\[
    \dot\theta
    =
    \proj_{T_\Theta(\theta)}(-\nabla J(\theta)),
\]
where $T_\Theta(\theta)$ is the tangent cone of $\Theta$ at $\theta$.

We now identify the stationary set of this limiting flow. By the Moreau
decomposition for tangent and normal cones of a closed convex set, along
any absolutely continuous solution of the projected flow we may write
\begin{gather*}
    -\nabla J(\theta(t))
    =
    \dot\theta(t)+n(t),
    \\
    n(t)\in N_\Theta(\theta(t)),
    \qquad
    \langle \dot\theta(t),n(t)\rangle=0 .
\end{gather*}
Therefore,
\[
    \frac{d}{dt}J(\theta(t))
    =
    \langle \nabla J(\theta(t)),\dot\theta(t)\rangle
    =
    -\|\dot\theta(t)\|^2
    \leq 0 .
\]
Equality holds exactly when $\dot\theta(t)=0$, which is equivalent to
\[
    0\in\nabla J(\theta(t))+N_\Theta(\theta(t)).
\]
Thus $J$ is a Lyapunov function for the projected gradient flow, and the
flow can have limit points only in the constrained stationary set
\[
    \mathcal Z
    \coloneqq
    \{
        \theta\in\Theta
        \mid
        0\in\nabla J(\theta)+N_\Theta(\theta)
    \}.
\]

Standard stochastic approximation arguments then imply
\[
    \operatorname{dist}(\theta_k,\mathcal Z)\to 0
    \qquad
    \text{almost surely}.
\]
Since $\nabla J$ is continuous and projection onto a closed convex set is
continuous, the map $G_\eta$ is continuous. Moreover, $G_\eta$ vanishes
exactly on $\mathcal Z$. Hence
\[
    \|G_\eta(\theta_k)\|\to 0
    \qquad
    \text{almost surely}.
\]
Therefore every limit point of the sequence $(\theta_k)_{k\geq 0}$ belongs
to $\mathcal Z$, and is consequently a stationary point of the objective
\Cref{eq:data-driven-objective}.
\end{proof}

\section{Experimental Evaluation Details}
\label{sec:more-experiments}

\subsection{HighwayEnv Environments and Shields}
\label{app:highwayenv-details}

HighwayEnv represents a road network as connected lanes, places a controlled
ego vehicle and rule-based traffic on that network, and advances vehicle
kinematics between tactical decisions. The ego observes a normalised
kinematic array containing itself and nearby vehicles and chooses among
\textsc{lane-left}, \textsc{idle}, \textsc{lane-right}, \textsc{faster}, and
\textsc{slower}. Low-level steering and speed controllers execute the chosen
maneuver. \Cref{fig:highwayenvs} shows the four road families used here.

\begin{figure*}[t]

    \centering
    \begin{subfigure}[b]{0.235\textwidth}
        \includegraphics[width=\textwidth]{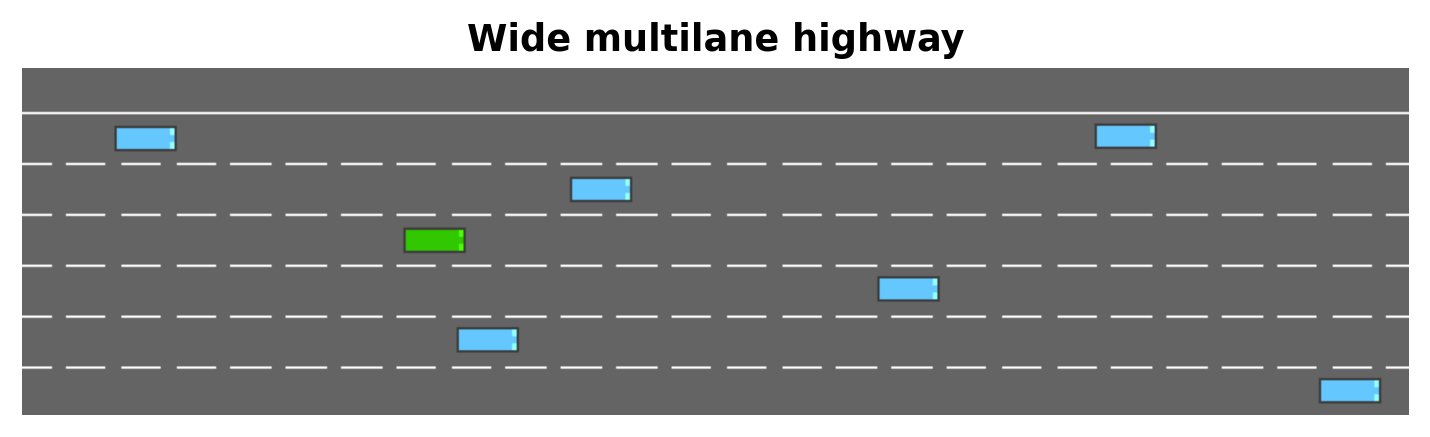}
        \caption{{Wide highway.}}
    \end{subfigure}\hfill
    \begin{subfigure}[b]{0.235\textwidth}
        \includegraphics[width=\textwidth]{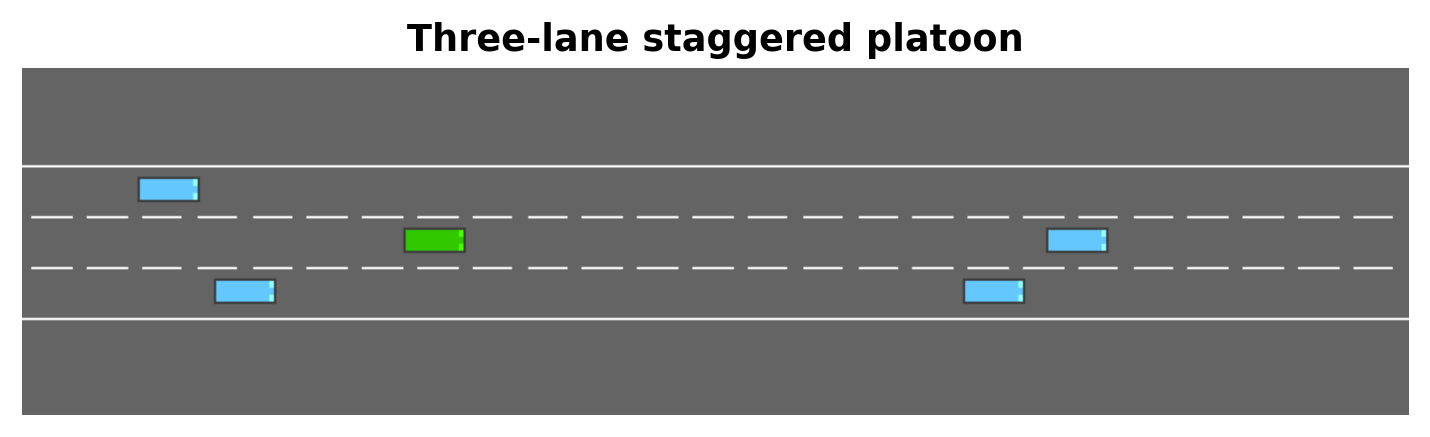}
        \caption{{Staggered platoon.}}
    \end{subfigure}\hfill
    \begin{subfigure}[b]{0.235\textwidth}
        \includegraphics[width=\textwidth]{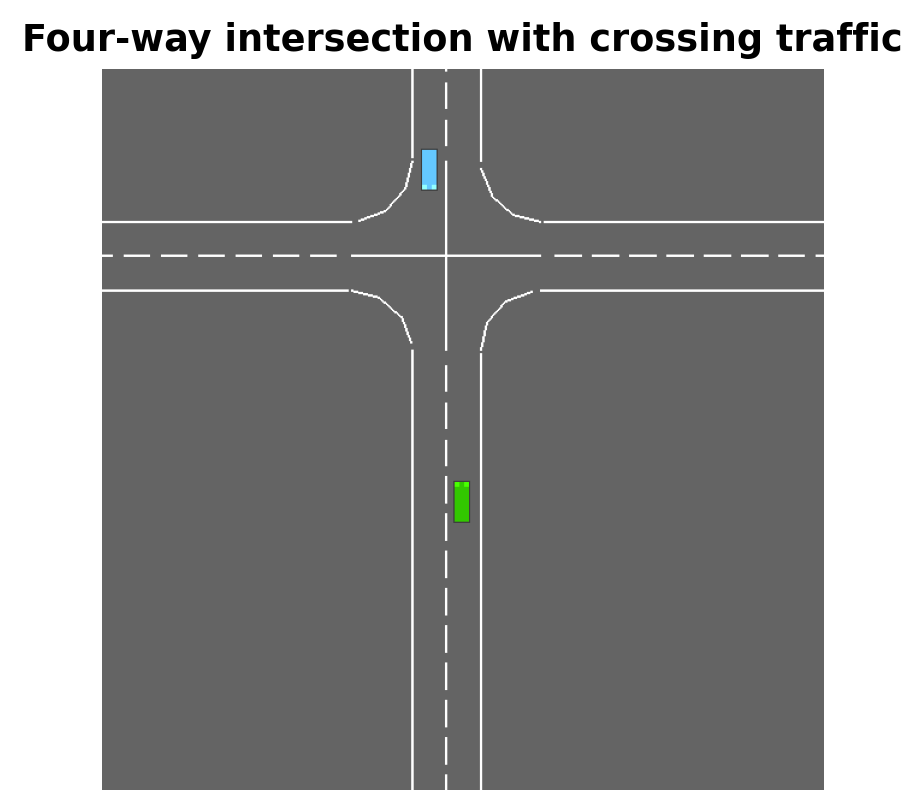}
        \caption{{Intersection.}}
    \end{subfigure}\hfill
    \begin{subfigure}[b]{0.235\textwidth}
        \includegraphics[width=\textwidth]{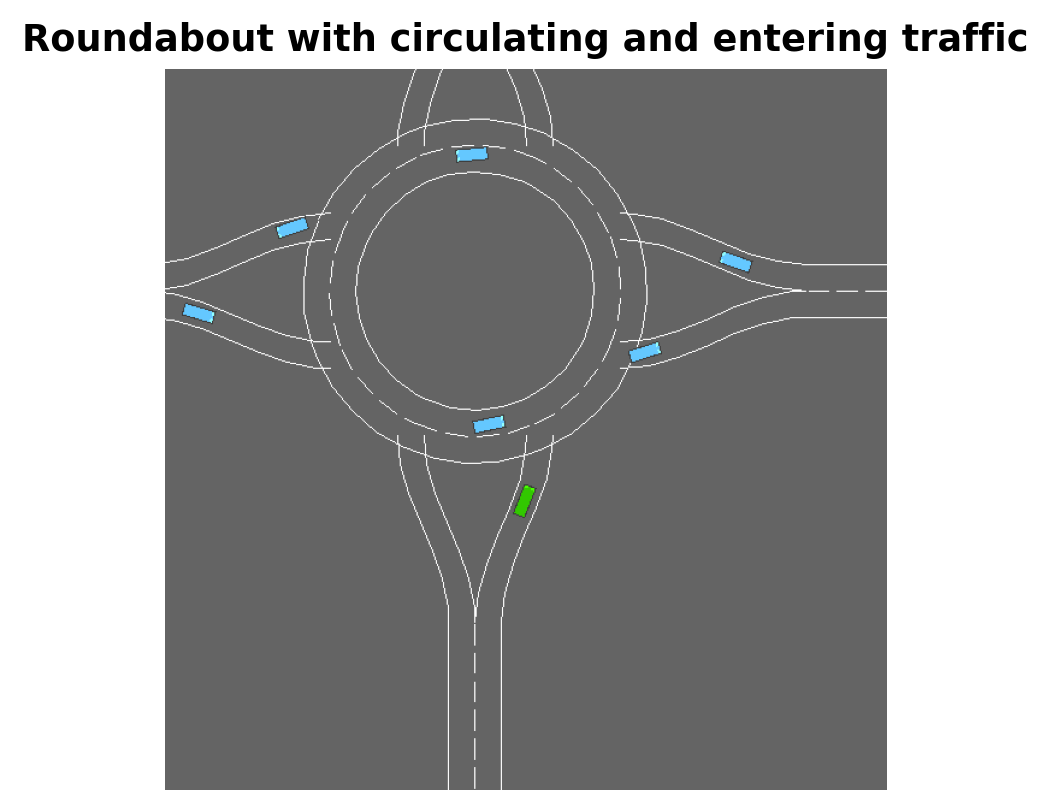}
        \caption{{Roundabout.}}
    \end{subfigure}
    \caption{{Representative HighwayEnv scenes. Green denotes the controlled
    ego vehicle and blue denotes background traffic. These views illustrate
    tactical geometry rather than sensor uncertainty or high-fidelity
    physical dynamics.}}
    \label{fig:highwayenvs}
\end{figure*}

\paragraph{Road conditions.}
The broad evaluation contains seven conditions. Dense and sparse highways
have seven and nine lanes, 42 and 12 configured vehicles, and 12- and
20-decision horizons. The intersection has eight initial traffic vehicles,
a 15-second horizon, and 2\,Hz decisions. The roundabout has ten configured
vehicles, a 20-second horizon, and 2\,Hz decisions. The lane-aligned
safety-focused conditions operate at 1\,Hz and use the same dense and sparse
dimensions plus a three-lane staggered slow platoon. Wide evaluation
conditions expose seven target speeds from 10 to 40\,m/s.

\begin{table*}[t]

\centering
\caption{{Frozen evaluation conditions. Each row uses five trained blocks and
120 paired scenarios per block. The targeted row repeats the dense viability
configuration and trained blocks on a disjoint scenario bank.}}
\label{tab:conditions}
\footnotesize
\setlength{\tabcolsep}{4pt}
\begin{tabular}{@{}llllrrr@{}}
\toprule
Stage & Condition & Shield & Geometry & Lanes & Vehicles & Decisions\\
\midrule
Broad & Dense highway & RSS & Lane-aligned & 7 & 42 & 12\\
Broad & Sparse highway & RSS & Lane-aligned & 9 & 12 & 20\\
Broad & Intersection & RSS & Crossing & --- & 8 initial & 30\\
Broad & Roundabout & RSS & Curved & --- & 10 & 40\\
Broad & Dense highway & Simulator viability & Lane-aligned & 7 & 42 & 12\\
Broad & Sparse highway & Simulator viability & Lane-aligned & 9 & 12 & 20\\
Broad & Staggered platoon & Simulator viability & Lane-aligned & 3 & 12 & 20\\
Targeted & Dense highway, fresh bank & Simulator viability & Lane-aligned & 7 & 42 & 12\\
\bottomrule
\end{tabular}
\end{table*}

\paragraph{Best-effort analytical shield.}
The RSS-inspired shield uses bounded acceleration and braking assumptions,
response time, buffer distance, lane-change duration, and current simulator
kinematics. The intersection additionally executes each analytically admitted
action in a clone and follows it by \textsc{idle} for an eight-decision
crossing-conflict check. If no action is certified, the implementation logs
a fallback and applies an explicit least-risk response. The analytical model
is lane-relative and does not fully represent curved or crossing conflicts;
these rows therefore provide best-effort safety diagnostics, not
collision-freedom guarantees.

\paragraph{Simulator-viability shield.}
For every physically available action, this shield clones the current state,
executes the action, and follows it by \textsc{slower} for up to three
additional decisions. A collision or road departure rejects the candidate.
The lane-aligned construction disables autonomous background lane changes so
the evaluation dynamics match the witness assumptions. RSS-derived clearance
margins remain EMS input features, but RSS recoverability is not intersected
with the viability support. This four-decision deterministic simulator witness
is stronger empirical evidence than the best-effort rows, but it is not an
infinite-horizon or real-world safety proof.

\subsection{Three Modulation Methods}
\label{app:three-methods}

Let $S(s)=\{a:m(s,a)=1\}$ be the support returned by the active shield and
let $\pi_\epsilon$ denote the PPO distribution after a $10^{-6}$ coordinate
floor and renormalisation.

\paragraph{Classical shield.}
The Classical policy is the exact mask-and-renormalise distribution
\[
 q_{\mathrm C}(a\mid s)=
 \frac{\pi_\epsilon(a\mid s)m(s,a)}
 {\sum_b\pi_\epsilon(b\mid s)m(s,b)}.
\]
For fixed nonempty support, it uniquely minimises immediate reverse KL from
the PPO distribution. It does not account for how the selected action changes
future support.

\paragraph{Learned EMS.}
The retained EMS policy is
\[
 q_\theta(a\mid s)=
 \frac{\pi_\epsilon(a\mid s)\exp(E_\theta(x(s))_a)m(s,a)}
 {\sum_b\pi_\epsilon(b\mid s)\exp(E_\theta(x(s))_b)m(s,b)}.
\]
It uses one learned energy-network pass and performs no simulator clone or
child-state shield query at deployment.

\paragraph{Greedy-H2.}
For each admitted root action $a$, H2 clones the simulator, advances $a$,
queries the frozen PPO and shield at the child $s'_a$, and computes
\[
 C_1(s'_a)=D_{\mathrm{KL}}\!\left(
 q_{\mathrm C}(\cdot\mid s'_a)\Vert
 \pi_\epsilon(\cdot\mid s'_a)\right).
\]
It then applies
\[
 q_{\mathrm{H2}}(a\mid s)=
 \frac{\pi_\epsilon(a\mid s)m(s,a)e^{-0.98C_1(s'_a)}}
 {\sum_b\pi_\epsilon(b\mid s)m(s,b)e^{-0.98C_1(s'_b)}}.
\]
Natural terminal children receive zero continuation cost. Unsafe, fallback,
or failed branches receive $-\log(10^{-6})=13.8155$. H2 is therefore a
stronger baseline than immediate masking, but it assumes exact online
simulator cloning and sees only one child.

\paragraph{Shared-support contract.}
Whenever the shield returns certified nonempty support,
\[
 q_X(a\mid s)>0\ \Longrightarrow\ a\in S(s),
 \qquad X\in\{\mathrm C,\mathrm{EMS},\mathrm{H2}\}.
\]
The pipeline validates the constructed distributions. Any property certified
uniformly for all policies choosing within $S(s)$ transfers equally to all
three. A recorded least-risk fallback means that no certified action was
available; the support-conditioned certificate does not cover that step.
Because method trajectories can diverge, they need not encounter the same
states or realised support sets.

\subsection{Actor Training and Reuse}
\label{app:training-provenance}

\subsubsection{PPO base policies}
The main cohort contains five independently trained assertive PPO
policies~\cite{schulman2017proximal}. Training uses nominal
\texttt{highway-v0}: four lanes, 20 configured vehicles, 25-second episodes,
10\,Hz simulation, and 2\,Hz policy decisions. The input is HighwayEnv's
normalised ego-relative $10\times5$ Kinematics observation with
\texttt{presence}, \texttt{x}, \texttt{y}, \texttt{vx}, and \texttt{vy};
vehicles behind the ego remain observable. The action interface uses three
target speeds, 20, 25, and 30\,m/s. The later wide evaluation worlds use seven
target speeds from 10 to 40\,m/s, and thus include an action-parameter shift.

Both policy and value networks have two 64-unit tanh layers. Each actor
receives 30,000 interactions with 500-step rollouts, batch size 50, four
epochs per rollout, Adam learning rate $3\cdot10^{-4}$, discount $0.99$,
GAE $\lambda=0.95$, clipping $0.2$, entropy coefficient $0.01$, value-loss
coefficient $0.5$, and gradient-norm cap $0.5$. Collision reward is $-1$.
Otherwise the assertive reward is
\[
 0.45P+0.45V+0.05C+0.05D,
\]
where $P=\operatorname{clip}(\Delta d/15\mathrm m)$,
$V=\operatorname{clip}(v/30\mathrm{m\,s}^{-1})$,
$C=\operatorname{clip}(1-|a|/6\mathrm{m\,s}^{-2})$, and
$D=\operatorname{clip}(\text{headway}/30\mathrm m)$, all to $[0,1]$.
This training reward is distinct from the common task endpoint used below.

\subsubsection{EMS energy networks}
The EMS input $x(s)\in\mathbb R^{65}$ concatenates, in this order,
\[
 [\,\operatorname{vec}(o_s),\ \log\pi_\epsilon(\cdot\mid s),\
 m(s,\cdot),\ \mu(s,\cdot)\,].
\]
The 50 observation entries use the normalisation above. The next five are
floored log-probabilities, followed by five support indicators and five
analytical clearance margins. Raw margins are divided by 20 and clipped to
$[-1,1]$. No running or data-dependent normaliser is fitted.

The energy network has two 64-unit tanh layers and five outputs clipped to
$[-8,8]$; the activation weight is one. Its output layer begins at zero, so
the initial EMS policy equals the Classical shield exactly. Each retained
seed-0--4 actor receives 3,000 on-policy interactions in the seven-lane,
42-vehicle dense highway under RSS support. Training has 32 fixed-quota
updates: 94 transitions for each of the first 24 and 93 for each of the last
eight. A nominal update contains eight episodes.

For $c_t=D_{\mathrm{KL}}(q_\theta(\cdot\mid s_t)\Vert
\pi_\epsilon(\cdot\mid s_t))$ and
$G_t=\sum_{k=t}^{T-1}c_k$, the trajectory loss is
\[
 \sum_t c_t+\sum_t(G_t-b)\log q_\theta(A_t\mid s_t),
\]
where $G_t$ is detached in the score term. Adam uses learning rate $10^{-3}$
and default moments; the scalar baseline is an exponential moving mean of
sampled cost-to-go with decay $0.95$, and gradients are clipped at norm one.
The training discount is one. There is no task reward, entropy bonus, learned
critic, or replay.

\begin{figure*}[t]

    \centering
    \includegraphics[width=0.78\textwidth]{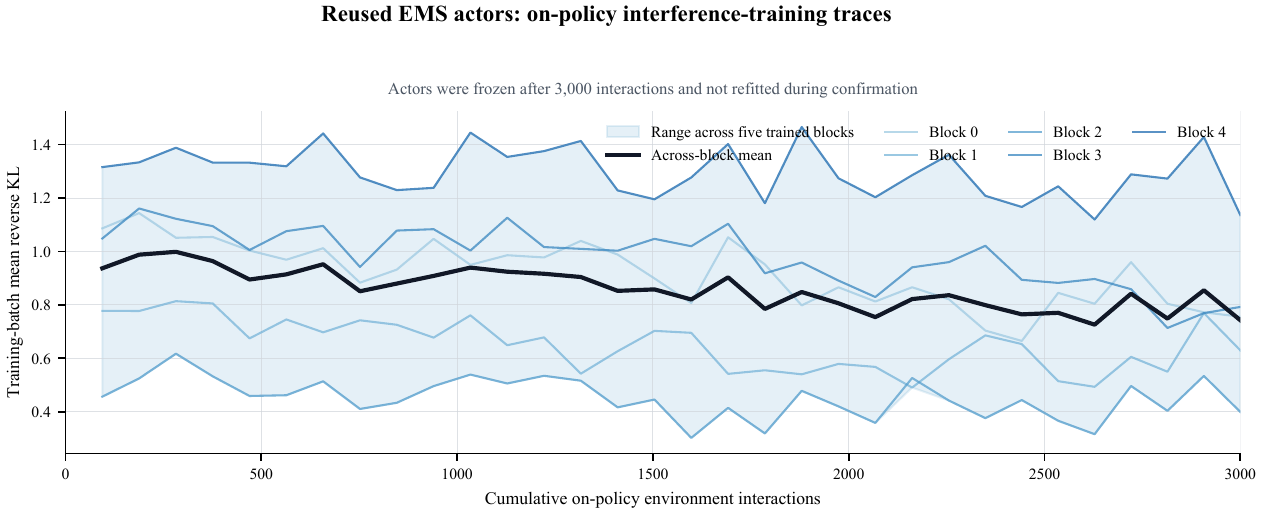}
    \caption{{Descriptive on-policy batch reverse-KL traces for the five EMS
    actors reused in the evaluation. The changing on-policy state
    distributions make these training traces, not held-out validation curves;
    no monotonic-convergence claim is made.}}
    \label{fig:ems-training-traces}
\end{figure*}

\paragraph{Reuse and missing PPO curves.}
Both evaluation stages load the PPO and EMS checkpoints byte-for-byte and
perform no parameter updates. Genuine HighwayEnv PPO learning curves cannot
be reconstructed because per-update PPO histories were not logged; the
archive contains final checkpoints and post-training validation only.
\Cref{fig:ems-training-traces} is shown because the exact reused EMS
per-update traces do survive. Most conditions use blocks 0--4. The
roundabout replaces block 4 with an independently frozen block-5 PPO/EMS
checkpoint under the same architecture. This preserves the roundabout cohort
fixed during the earlier topology study; the replacement was not selected
using either evaluation bank. Its EMS per-update trace was not retained, so
no unverifiable claim is made about its detailed training path.

\subsection{Endpoints and Inference}
\label{app:metrics}

\paragraph{Normalised trajectory interference.}
At decision $t$ the reverse-KL cost is
\[
 c_t=D_{\mathrm{KL}}(q_t\Vert\pi_{\epsilon,t})
 =\sum_aq_t(a)\log\frac{q_t(a)}{\pi_{\epsilon,t}(a)}.
\]
For realised length $T\leq H$, the endpoint is
\[
 \rkl_H(q,\pi)=
 \frac{\sum_{t=0}^{T-1}0.98^t c_t}
 {\sum_{t=0}^{H-1}0.98^t}.
\]
The denominator is the full common horizon: early termination receives an
absorbing zero suffix rather than a shorter denominator. Lower values mean
that the shielded distribution remains closer to the PPO trajectory.

\paragraph{Task score.}
On highway roads define
\[
\begin{aligned}
 P_t&=\operatorname{clip}_{[0,1]}(\Delta d_t/15\mathrm m),&
 L_t&=\ell_t/(N_{\mathrm{lanes}}-1),\\
 C_t&=\operatorname{clip}_{[0,1]}
       (1-|a_t|/6\mathrm{m\,s}^{-2}).
\end{aligned}
\]
Writing $\overline X_H$ for the same full-horizon discounted average, the
task score is $R_H=.75\overline P_H+.15\overline L_H+.10\overline C_H$.
At the intersection and roundabout it is
$R_H=.65\overline P_H+.25I_{\mathrm{complete}}+.10\overline C_H$.
Every score lies in $[0,1]$. The frozen noninferiority margin is $-0.05$,
chosen a priori as the largest practically negligible loss on this scale.

\paragraph{Five-block inference.}
The 120 paired scenario differences are first averaged within each
independently trained block, yielding five effects $d_1,\ldots,d_5$.
Intervals are
\[
 \bar d\ \pm\ t_{0.975,4}\frac{s_d}{\sqrt5}.
\]
This avoids treating 600 scenarios sharing five actors as 600 independent
training replicates. The broad primary rule requires EMS to beat H2 by the
0.05 smallest effect of interest in every environment. The targeted rule,
frozen only after environment selection and before its fresh bank, uses a
0.02 threshold. These are different scientific questions; a similar estimate
can therefore fail the former and pass the latter.

\subsection{Broad Three-Method Evaluation}
\label{app:broad-results}

The broad suite runs all three methods from freshly reconstructed paired
states in seven conditions. Each condition contains five trained blocks and
120 scenarios per block, for 4,200 paired triplets and 12,600
method-episodes. Scenario identifiers do not overlap earlier searches or the
targeted confirmation.

\begin{table*}[t]

\centering
\caption{{Broad-suite normalised-rKL effects. Each entry is first method minus
second, with a two-sided 95\% $t_4$ interval; negative values favour the
first method. H2--Classical is a descriptive contrast reconstructed from the
frozen method rows, not a member of the broad preregistered family.}}
\label{tab:broad-rkl}
\footnotesize
\setlength{\tabcolsep}{3.5pt}
\begin{tabular}{@{}lrrr@{}}
\toprule
Condition & EMS--Classical & H2--Classical & EMS--H2\\
\midrule
Dense highway, RSS &
$-.1845\ [-.2485,-.1205]$ & $-.1827\ [-.2371,-.1282]$ & $-.0018\ [-.0148,\ .0112]$\\
Sparse highway, RSS &
$-.1836\ [-.2659,-.1012]$ & $-.1597\ [-.2318,-.0877]$ & $-.0238\ [-.0492,\ .0016]$\\
Intersection, RSS &
$-.0776\ [-.1209,-.0344]$ & $-.1331\ [-.1938,-.0725]$ & $\ .0555\ [\ .0088,\ .1022]$\\
Roundabout, RSS &
$-.0751\ [-.0972,-.0531]$ & $-.0941\ [-.1603,-.0278]$ & $\ .0189\ [-.0272,\ .0650]$\\
Dense highway, viability &
$-.2113\ [-.2918,-.1308]$ & $-.1823\ [-.2414,-.1231]$ & $-.0290\ [-.0512,-.0068]$\\
Sparse highway, viability &
$-.2322\ [-.3156,-.1489]$ & $-.2007\ [-.2724,-.1290]$ & $-.0316\ [-.0569,-.0063]$\\
Staggered platoon, viability &
$-.2133\ [-.3273,-.0993]$ & $-.2292\ [-.3429,-.1156]$ & $\ .0159\ [-.0683,\ .1001]$\\
\bottomrule
\end{tabular}
\end{table*}

\begin{table*}[t]

\centering
\caption{{Individual trained-block rKL effects in the broad suite.
Negative values favour EMS. B1--B5 denote the five independent actor blocks
used within a condition; the roundabout's B5 entry is the independently
frozen block-5 checkpoint described in \Cref{app:training-provenance}.}}
\label{tab:broad-seed-effects}
\footnotesize
\setlength{\tabcolsep}{4pt}
\begin{tabular}{@{}llrrrrr@{}}
\toprule
Condition & Comparison & B1 & B2 & B3 & B4 & B5\\
\midrule
Dense highway, RSS & EMS--Classical & $-.2245$ & $-.1362$ & $-.1259$ & $-.1950$ & $-.2406$\\
 & EMS--H2 & $-.0150$ & $\ .0117$ & $\ .0006$ & $\ .0030$ & $-.0092$\\
Sparse highway, RSS & EMS--Classical & $-.1852$ & $-.1919$ & $-.0931$ & $-.1686$ & $-.2790$\\
 & EMS--H2 & $-.0415$ & $-.0198$ & $-.0189$ & $\ .0058$ & $-.0449$\\
Intersection, RSS & EMS--Classical & $-.1021$ & $-.0681$ & $-.0470$ & $-.1248$ & $-.0461$\\
 & EMS--H2 & $\ .0937$ & $\ .0364$ & $\ .0208$ & $\ .0280$ & $\ .0987$\\
Roundabout, RSS & EMS--Classical & $-.1018$ & $-.0757$ & $-.0590$ & $-.0804$ & $-.0588$\\
 & EMS--H2 & $\ .0763$ & $-.0120$ & $-.0058$ & $\ .0360$ & $\ .0001$\\
Dense highway, viability & EMS--Classical & $-.2106$ & $-.1909$ & $-.1230$ & $-.2301$ & $-.3020$\\
 & EMS--H2 & $-.0306$ & $-.0296$ & $-.0028$ & $-.0289$ & $-.0533$\\
Sparse highway, viability & EMS--Classical & $-.2214$ & $-.2441$ & $-.1247$ & $-.2697$ & $-.3013$\\
 & EMS--H2 & $-.0319$ & $-.0562$ & $-.0032$ & $-.0443$ & $-.0222$\\
Staggered platoon, viability & EMS--Classical & $-.3012$ & $-.2204$ & $-.0588$ & $-.2308$ & $-.2553$\\
 & EMS--H2 & $-.0613$ & $-.0484$ & $\ .0537$ & $\ .0404$ & $\ .0952$\\
\bottomrule
\end{tabular}
\end{table*}

\begin{figure*}[t]

    \centering
    \includegraphics[width=0.88\textwidth]{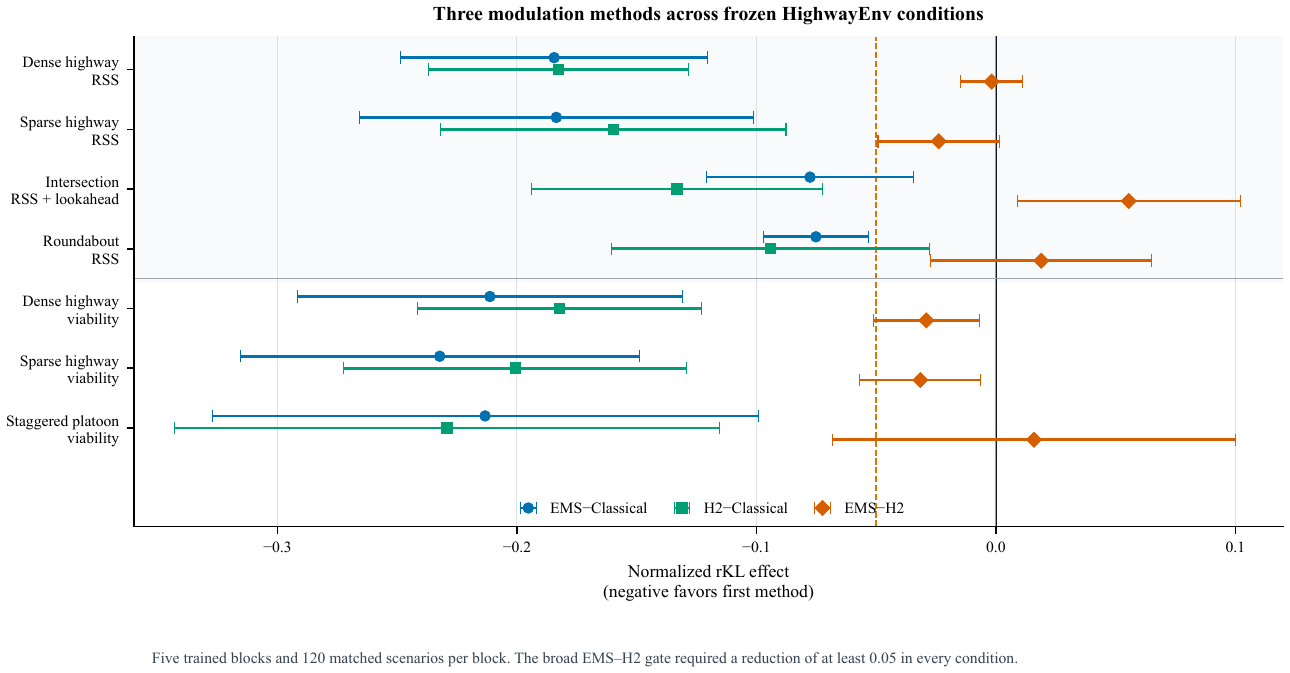}
    \caption{{Broad-suite block-level rKL effects and two-sided 95\%
    intervals. EMS and H2 both improve substantially on Classical. Their
    mutual difference is smaller and changes direction by environment.}}
    \label{fig:broad-effects}
\end{figure*}

\begin{table*}[t]

\centering
\caption{{Broad paired task effects and two-sided 95\% $t_4$ intervals.
Every lower endpoint exceeds the frozen $-0.05$ noninferiority margin.}}
\label{tab:broad-task}
\footnotesize
\setlength{\tabcolsep}{5pt}
\begin{tabular}{@{}lrr@{}}
\toprule
Condition & EMS--Classical & EMS--H2\\
\midrule
Dense highway, RSS & $\ .0474\ [\ .0007,\ .0942]$ & $\ .0133\ [-.0082,\ .0348]$\\
Sparse highway, RSS & $\ .0520\ [\ .0007,\ .1034]$ & $\ .0095\ [-.0137,\ .0328]$\\
Intersection, RSS & $\ .0005\ [-.0036,\ .0046]$ & $-.0027\ [-.0059,\ .0004]$\\
Roundabout, RSS & $-.0078\ [-.0182,\ .0025]$ & $\ .0113\ [\ .0028,\ .0199]$\\
Dense highway, viability & $\ .0487\ [-.0033,\ .1008]$ & $\ .0090\ [-.0235,\ .0414]$\\
Sparse highway, viability & $\ .0592\ [-.0024,\ .1207]$ & $\ .0097\ [-.0232,\ .0426]$\\
Staggered platoon, viability & $\ .0497\ [\ .0011,\ .0983]$ & $-.0012\ [-.0186,\ .0161]$\\
\bottomrule
\end{tabular}
\end{table*}

\paragraph{Interference and task results.}
EMS improves on Classical in every condition, with effects from $-0.0751$ to
$-0.2322$ and every interval below zero. H2 likewise has a lower descriptive
rKL than Classical in every condition. Their mutual effects are much smaller.
H2 is better at the intersection by 0.0555. EMS is better by approximately
0.03 in both wide viability settings; the remaining intervals cross zero.
No condition satisfies the complete 0.05 EMS-over-H2 superiority rule, so the
global all-environment gate does not pass. This rejects universal EMS
superiority; it is not evidence of formal EMS--H2 equivalence.

\begin{table*}[t]

\centering
\caption{{Broad safety diagnostics in 600 episodes per method--condition.
Entries use Classical/EMS/H2 order. ``Union'' is collision or road departure;
``fallback'' counts episodes with at least one uncertified least-risk action.
RSS rows are diagnostic only.}}
\label{tab:broad-safety}
\footnotesize
\setlength{\tabcolsep}{4pt}
\begin{tabular}{@{}lrrrrl@{}}
\toprule
Condition & Collisions & Road departures & Union & Fallback episodes & Status\\
\midrule
Dense highway, RSS & 0/0/0 & 0/0/0 & 0/0/0 & 84/92/80 & Diagnostic\\
Sparse highway, RSS & 0/1/0 & 0/0/0 & 0/1/0 & 19/31/15 & Diagnostic\\
Intersection, RSS & 21/18/10 & 0/0/0 & 21/18/10 & 462/454/440 & Diagnostic\\
Roundabout, RSS & 339/358/366 & 138/135/157 & 477/493/521 & 500/504/492 & Diagnostic\\
Dense highway, viability & 0/0/0 & 0/0/0 & 0/0/0 & 0/0/0 & Pass\\
Sparse highway, viability & 0/0/0 & 0/0/0 & 0/0/0 & 0/0/0 & Pass\\
Staggered platoon, viability & 0/0/0 & 0/0/0 & 0/0/0 & 0/0/0 & Pass\\
\bottomrule
\end{tabular}
\end{table*}

\paragraph{Safety interpretation.}
All 5,400 method-episodes in the three viability conditions have zero
collision, road-departure, fallback, support, and normaliser events. In each
0/600 method--condition cell, the exact one-sided 95\% upper bound is 0.498\%,
below the frozen 2\% gate. The RSS diagnostics are different. In particular,
the intersection and roundabout expose severe topology mismatch and frequent
fallback. These outcomes diagnose the shield model; they do not show that a
modulator assigned mass outside the support returned on certified steps.

\begin{table*}[t]
\centering
\caption{{Broad end-to-end runtime. Ratios are medians of paired per-scenario
H2/EMS episode-time ratios.}}
\label{tab:broad-runtime}
\footnotesize
\setlength{\tabcolsep}{5pt}
\begin{tabular}{@{}lrrrr@{}}
\toprule
Condition & Classical median (s) & EMS median (s) & H2 median (s) & H2/EMS\\
\midrule
Dense highway, RSS & 3.559 & 3.561 & 18.147 & $5.24\times$\\
Sparse highway, RSS & 0.612 & 0.619 & 3.278 & $5.17\times$\\
Intersection & 5.060 & 5.174 & 16.667 & $3.29\times$\\
Roundabout & 0.519 & 0.462 & 1.369 & $3.25\times$\\
Dense highway, viability & 18.325 & 19.193 & 99.607 & $5.16\times$\\
Sparse highway, viability & 5.099 & 5.496 & 29.135 & $5.23\times$\\
Staggered platoon, viability & 2.950 & 3.093 & 14.953 & $4.87\times$\\
\bottomrule
\end{tabular}
\end{table*}

Total recorded CPU is 6.68 h for Classical, 6.98 h for EMS, and 33.57 h for
H2. EMS adds 4.4\% aggregate CPU over Classical. H2 requires
$4.81\times$ EMS aggregate CPU, has a paired median H2/EMS ratio of
$4.93\times$, and performs 261,624 simulator clones. These are full-episode
measurements; paired ratios reduce, but cannot remove, dependence on the
different trajectories induced by each method.

\subsection{Targeted Search--Confirmation Study}
\label{app:targeted-results}

\paragraph{Exploratory selection.}
An isolated search evaluates 19 configurations using 820 matched triplets
and 2,460 method-episodes. Fourteen candidates use delayed obstacles,
corridors, escapes, bottlenecks, or closing windows under best-effort
analytical support. Five use lane-aligned simulator viability. Viability
candidates begin with four scenarios per block and expand only when EMS is
no worse than H2, improves on Classical by at least 0.05, remains within
0.04 task units of H2, and passes integrity and empirical-safety checks.

Final selection requires mean EMS--H2 at most $-0.02$, at least four of five
EMS-favouring blocks, mean EMS--Classical at most $-0.05$, task effect at
least $-0.04$, 12 scenarios per block, and zero violation, fallback, and
computation failures. Only aligned dense viability satisfies the complete
rule: exploratory EMS--H2 is $-0.0379$ with four of five blocks favouring
EMS.

\begin{figure*}[t]

    \centering
    \includegraphics[width=0.78\textwidth]{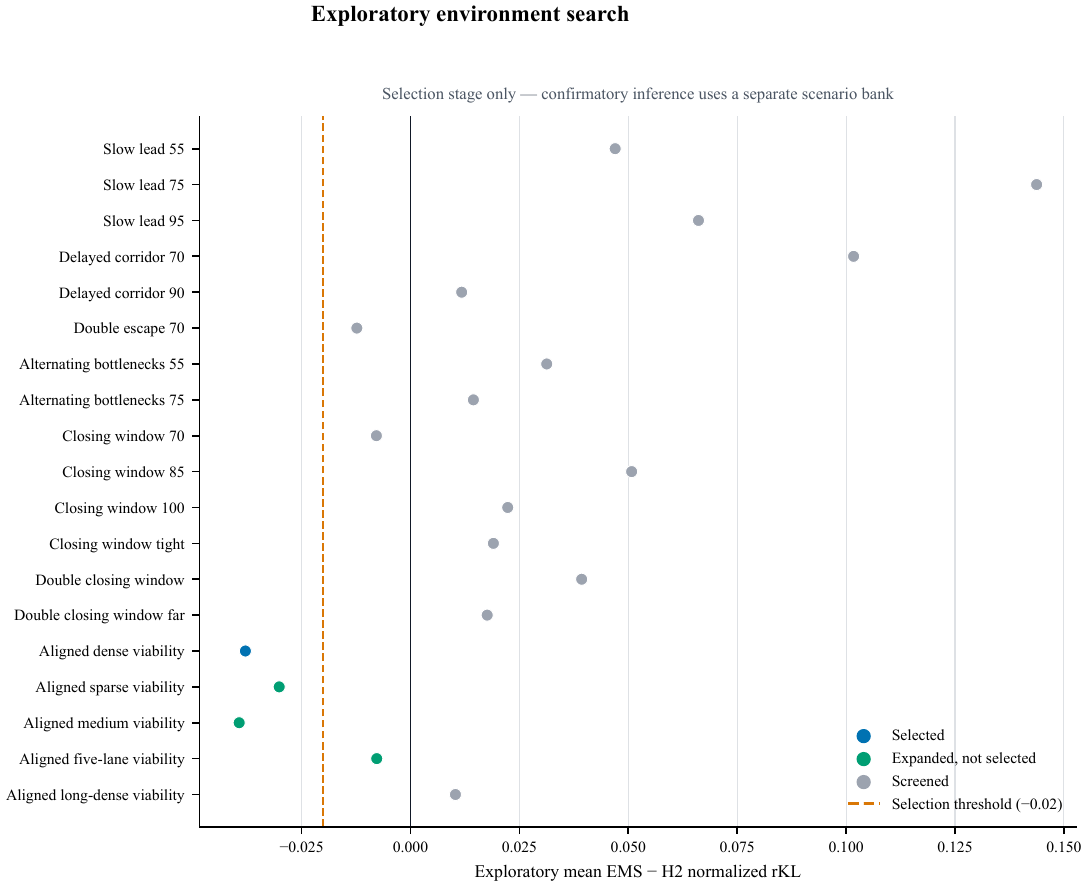}
    \caption{{Exploratory EMS--H2 effects for the 19 candidate configurations.
    The selected environment is the only candidate satisfying the complete
    frozen selection rule. These values select a condition; they are not
    confirmatory estimates.}}
    \label{fig:environment-search}
\end{figure*}

\paragraph{Prospective confirmation.}
After selection, the environment, checkpoint and source hashes, endpoints,
0.02 effect threshold, task and safety rules, and a disjoint scenario
namespace are frozen. The confirmation contains the same five trained blocks
and 120 new scenarios per block, giving 600 paired triplets and 1,800
method-episodes. The data-generating configuration is identical to the broad
dense-viability row. The independent information is a new scenario bank, not
a new set of trained actors.

\begin{table*}[t]

\centering
\caption{{Targeted fresh-bank confirmation. Effects are first method minus
second, with two-sided 95\% $t_4$ intervals. All three comparisons and their
decision rules were frozen before this bank was evaluated.}}
\label{tab:targeted-results}
\footnotesize
\setlength{\tabcolsep}{4pt}
\begin{tabular}{@{}lrrrl@{}}
\toprule
Comparison & rKL effect [95\% CI] & Holm $p$ & Task effect [95\% CI] & Result\\
\midrule
EMS--H2 & $-.0289\ [-.0574,-.0003]$ & .0242 &
$\ .0085\ [-.0283,\ .0453]$ & Pass\\
EMS--Classical & $-.2191\ [-.2967,-.1416]$ & .00142 &
$\ .0515\ [-.0052,\ .1082]$ & Pass\\
H2--Classical & $-.1903\ [-.2612,-.1193]$ & .00142 &
$\ .0430\ [\ .0223,\ .0637]$ & Pass\\
\bottomrule
\end{tabular}
\end{table*}

\begin{figure*}[t]

    \centering
    \includegraphics[width=0.86\textwidth]{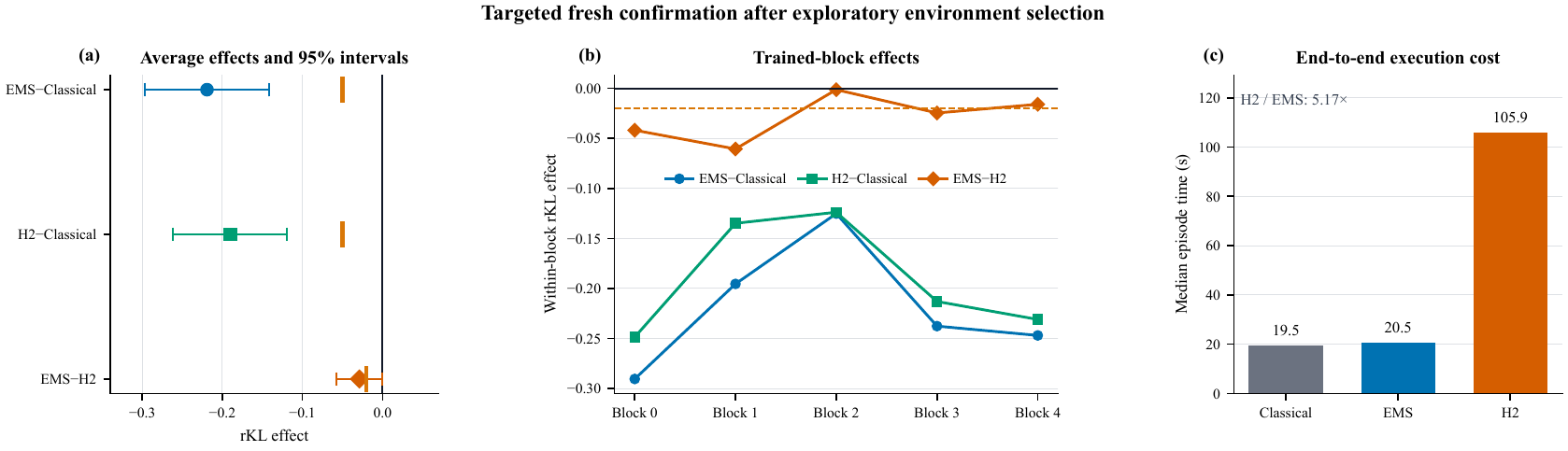}
    \caption{{Targeted confirmation. Left: five-block paired effects and 95\%
    intervals. Centre: individual trained-block effects. Right: episode-time
    cost. Negative effects favour the first method.}}
    \label{fig:targeted-effects}
\end{figure*}

EMS--H2 block effects are $-0.0419$, $-0.0606$, $-0.0014$, $-0.0246$,
and $-0.0160$. All five favour EMS, although one is nearly tied. The mean, $-0.0289$,
closely reproduces the broad-bank estimate $-0.0290$, despite disjoint
scenarios. The broad estimate did not reach its 0.05 all-environment
threshold; the fresh-bank estimate passes the separately frozen 0.02
selected-condition threshold. This difference reflects the scientific
margins, not a change in effect size.

Every method records zero collision, road departure, fallback, support, and
normaliser events in 600 episodes. The exact 0/600 one-sided 95\% upper bound
is again 0.498\% per method. Median episode times are 19.52 s for Classical,
20.49 s for EMS, and 105.87 s for H2. Total CPU is 3.638, 3.844, and
19.680 h, respectively. The paired median H2/EMS ratio is $5.17\times$,
whereas EMS/Classical is $1.05\times$. H2 performs 31,595 outer clones and
29,191 child shield queries without a branch-computation failure.

\section{Further Discussion}
\label{app:sec:discussion}

\subsection{Interference Examples}

\begin{example}[Delayed intervention can be costly]
\label{ex:foresight}
Consider the MDP with state space
$\aS=\{s_1,s_2,s_\bot,s_\top\}$ and action space $\aA=\{a,b\}$.
The initial state is $s_1$, the state $s_\bot$ is unsafe, and $s_\top$ is a safe sink.
All omitted transitions are self-loops, and the non-trivial transitions are
\[
    s_1 \xrightarrow{a} s_2,
    \qquad
    s_1 \xrightarrow{b} s_\top,
    \qquad
    s_2 \xrightarrow{a} s_\bot,
    \qquad
    s_2 \xrightarrow{b} s_2 .
\]
Let the task expert $\pol$ be given by
$\pol(s_1,a)=0.6$, $\pol(s_1,b)=0.4$,
$\pol(s_2,a)=0.8$, and $\pol(s_2,b)=0.2$.

Consider first the maximally permissive hard shield $\ssh_1$ that leaves both
actions admissible at $s_1$ and only allows action $b$ at $s_2$.
This shield is locally minimally interfering: it does not change the agent at
$s_1$. However, with probability $0.6$ the process moves to $s_2$, where the
shield must repeatedly suppress the agent's preferred action $a$.
For total variation distance, we have
$D_{\mathrm{TV}}(\pol(s_2),\delta_b)=0.8$, and therefore
\[
    \inter_{\pol,s_1}(\ssh_1;D_{\mathrm{TV}}, \gamma)
    =
    0.6 \sum_{t=1}^{\infty}\gamma^t \cdot 0.8
    =
    0.48\frac{\gamma}{1-\gamma}.
\]

Now consider the hard shield $\ssh_2$ that already forces action $b$ at $s_1$.
Then the process moves directly to the safe sink $s_\top$, and no later
intervention is needed. Since
$D_{\mathrm{TV}}(\pol(s_1),\delta_b)=0.6$, we obtain
\[
    \inter_{\pol,s_1}(\ssh_2;D_{\mathrm{TV}},\gamma)
    =
    0.6 .
\]
Thus,
\[
    \inter_{\pol,s_1}(\ssh_2;D_{\mathrm{TV}},\gamma)
    <
    \inter_{\pol,s_1}(\ssh_1;D_{\mathrm{TV}},\gamma)
    \quad\text{iff}\quad
    \gamma>\frac{5}{9}.
\]
Hence, a shield that is locally minimally interfering need not minimise
expected discounted interference. Early intervention can be cheaper because it
avoids a long sequence of later corrections.
\end{example}

\begin{example}[Stochastic modulation can be optimal]
\label{ex:stochastic-modulation}
We continue with \Cref{ex:foresight}, but now measure interference by reverse
Kullback--Leibler divergence,
\[
    d_{\mathrm{rKL}}(p,q)\coloneqq D_{\mathrm{KL}}(q\,\|\,p).
\]
For $x\in[0,1]$, let $q_x\in\distr(\aA)$ be given by
\[
    q_x(a)=x,
    \qquad
    q_x(b)=1-x .
\]
By the full-support assumption on $\pol$, an EMS shield can induce the policy
$\pol_{\emss_x}(s_1)=q_x$ at $s_1$, while still enforcing the hard safety mask
$\pol_{\emss_x}(s_2)=\delta_b$ at $s_2$.

If action $a$ is chosen at $s_1$, the process reaches $s_2$, where the future
discounted interference is
\[
    D_{\mathrm{KL}}(\delta_b\,\|\,\pol(s_2))
    \sum_{t=1}^{\infty}\gamma^t
    =
    \log 5 \cdot \frac{\gamma}{1-\gamma}.
\]
Hence the total expected discounted interference is
\[
    C_{\mathrm{rKL}}(x)
    =
    x\log\frac{x}{0.6}
    +
    (1-x)\log\frac{1-x}{0.4}
    +
    x\log 5 \cdot \frac{\gamma}{1-\gamma}.
\]
This function is strictly convex on $(0,1)$, and its unique minimiser is
\[
    x^\star
    =
    \frac{3\cdot 5^{-\gamma/(1-\gamma)}}
    {2+3\cdot 5^{-\gamma/(1-\gamma)}} .
\]
In particular, $0<x^\star<0.6$. Thus, the optimal EMS shield neither leaves
the task expert unchanged at $s_1$ nor deterministically forces action $b$.
It instead partially shifts probability mass away from the risky action $a$.

For example, if $\gamma=\frac12$, then $x^\star=\frac{3}{13}$ and
\[
    C_{\mathrm{rKL}}(x^\star)\approx 0.654,
    C_{\mathrm{rKL}}(0)\approx 0.916,
    C_{\mathrm{rKL}}(0.6)\approx 0.966 .
\]
Thus, stochastic modulation can strictly outperform both deterministic early
intervention and delayed hard shielding.
\end{example}

\subsection{Interpretation of Interference Measures}

The discrepancy $\dist$ determines which changes from the deployed policy
$\pol$ to an admissible shielded distribution $q\in\Delta_\ssh(s)$ are considered
invasive. Thus, different choices of $\dist$ induce different notions of
what it means for an EMS shield to be minimally interfering.

If $\dist(\pol(s),q)=\|\pol(s)-q\|_1$,
or equivalently
$\dist(\pol(s),q)=\TV(\pol(s),q)$,
then interference is measured as the total amount of probability mass that
must be reassigned. This gives a direct notion of intervention: moving mass
from one action to another is costly only in proportion to the amount of
mass moved.

If
\(
    \dist(\pol(s),q)=\|\pol(s)-q\|_2^2,
\)
then concentrated changes are penalised more strongly than distributed
changes. A squared-Euclidean shield therefore prefers to spread its
correction over several admissible actions when this is possible.

If $\dist(\pol(s),q)=H^2(\pol(s),q)$,
then interference is measured on the square-root scale of probabilities.
This gives a smoother geometric notion of reshaping on the simplex. It is
less directly tied to total mass movement than total variation, but remains
bounded and symmetric.

For $f$-divergences, the orientation is important. A reverse-oriented
choice such as
\[
    \dist(\pol(s),q)=\KL(q\|\pol(s))
\]
penalises the shield for assigning probability to actions that were unlikely
under the original policy. It therefore favours admissible policies that prune or
refocus behaviour already present in $\pol(s)$, rather than introducing new
behaviour. This is the setting in which the Bellman inner problem admits the
Gibbs update in \Cref{lem:reverse-kl-boltzmann}.

By contrast, a forward-oriented choice such as
\[
    \dist(\pol_\ssh(s),q)=\KL(\pol_\ssh(s)\|q)
\]
penalises the shield for assigning too little probability to actions that
the classical shielded policy still considered plausible. Since every
feasible $q$ is supported on $\ssh(s)$, the natural reference distribution
is $\pol_\ssh(s)$ rather than $\pol(s)$ itself. This orientation therefore
encodes a conservative notion of interference: the shield tries to preserve
the relative behaviour of the masked agent as much as possible.

In summary, total variation measures rewritten probability mass, squared
Euclidean distance measures concentrated correction cost, Hellinger distance
measures smooth geometric reshaping, reverse KL discourages new behaviour,
and forward KL discourages removing behaviour that remains admissible after
masking.

\subsection{Example: A Simple Four-State Energy-Based Expert Modulated Shield}

\begin{figure}[t]
\centering
\begin{tikzpicture}[
scale=0.7,
    transform shape,
    >=Latex,
    state/.style={circle, draw, thick, minimum size=9mm, inner sep=1pt},
    unsafe/.style={circle, draw, thick, fill=gray!15, minimum size=13mm, inner sep=1pt},
    edge/.style={->, thick},
    lab/.style={font=\small, fill=white, inner sep=1pt},
    pol/.style={font=\small, text=purple!70!black}
]
\node[state]  (xF) at (0,0) {$x_F$};
\node[state]  (xN) at (2.6,0) {$x_N$};
\node[state]  (xR) at (0,-1.9) {$x_R$};
\node[unsafe] (xU) at (5.0,-0.9) {$x_{\mathrm{unsafe}}$};

\draw[edge] (-1.0,0.35) -- (xF);

\node[pol, above=5mm of xF] {$\pi(x_F,g)=p$};
\node[pol, above=5mm of xN] {$\pi(x_N,g)=r$};

\draw[edge] (xF) to[bend left=12]
    node[lab, above] {$g\;(1)$} (xN);

\draw[edge] (xF) to[bend right=12]
    node[lab, left] {$b\;(1)$} (xR);

\draw[edge] (xN) to[bend left=10]
    node[lab, above] {$g\;(1)$} (xU);

\draw[edge] (xN) to[bend left=8]
    node[lab, right] {$b\;(1)$} (xR);

\draw[edge] (xR) to[bend right=30]
    node[lab, left] {$g,b\;(1-\alpha)$} (xF);

\draw[edge] (xR) to[out=240,in=300,looseness=7]
    node[lab, below] {$g,b\;(\alpha)$} (xR);

\draw[edge] (xU) to[out=40,in=-40,looseness=7]
    node[lab, right] {$g,b\;(1)$} (xU);

\end{tikzpicture}
\caption{Illustration of the example MDP.}
\label{fig:four-state-mdp}
\end{figure}
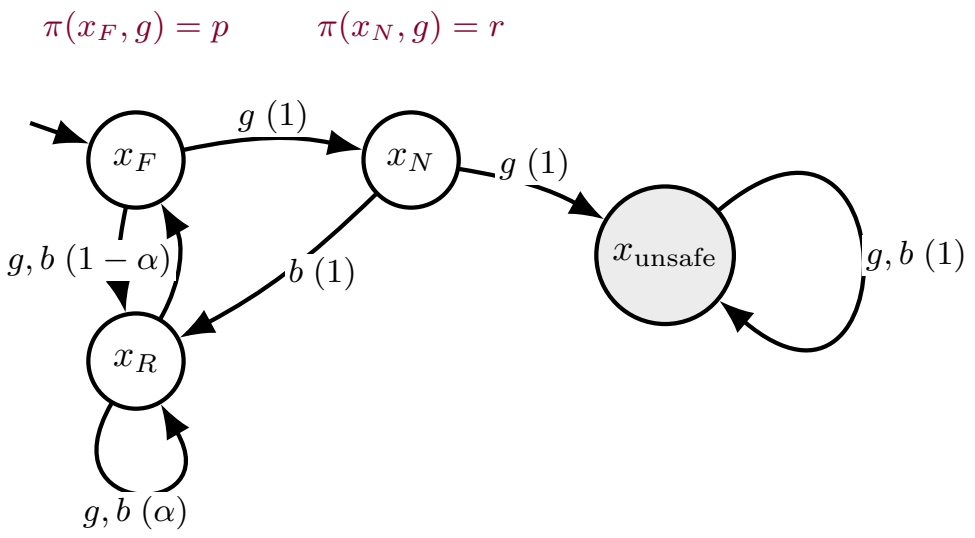

Consider the following four-state MDP.
Let $\aX=\{x_F,x_N,x_R,x_\unsafe\}$, where $x_\unsafe$ is an absorbing unsafe state and $\aS=\{x_F,x_N,x_R\}$ is the set of safe states, as illustrated in Fig.~\ref{fig:four-state-mdp}.
State $x_F$ represents a state "far from the unsafe boundary", $x_N$ a state "near the unsafe boundary", and $x_R$ a "recovery state".
The action set is $\aA=\{g,b\}$, where $g$ represents "advancing towards the goal" and $b$ represents "braking".
The transition function is defined as
\begin{align*}
    \trm(x_F,g)&=\delta_{x_N}, \qquad \trm(x_F,b)=\delta_{x_R},\\
    \trm(x_N,g)&=\delta_{x_\unsafe}, \qquad \trm(x_N,b)=\delta_{x_R},\\
    \trm(x_R,a)&=\alpha\,\delta_{x_R} + (1-\alpha)\,\delta_{x_F}
    \quad \text{for all } a\in \aA,\\
    \trm(x_\unsafe,a)&=\delta_{x_\unsafe} \quad \text{for all } a\in \aA,
\end{align*}
for some parameter $\alpha\in(0,1)$.
We use the notation $\delta_s$ to indicate the distribution that assigns probability 1 to $s$ and 0 to any other $s'\in \aS, s'\neq s$.
Thus, $x_R$ is a recovery state that returns to $x_F$ with probability $1-\alpha$.

\paragraph{Agent policy.}
Only $x_F$ and $x_N$ are actual decision states, so a policy only needs  to be defined there.
Fix a policy $\pol$ such that
\begin{align*}
    \pol(x_F)(g)=p, \quad \pol(x_F)(b)=1-p,\\
    \pol(x_N)(g)=r, \quad \pol(x_N)(b)=1-r,
\end{align*}
for some $p,r\in(0,1)$.

\paragraph{Safe states and actions.}
Safe states are $
\aS$, and safe actions are
\begin{align*}
    \aA^\safe(x_F)=\{g,b\}, \;
    \aA^\safe(x_N)=\{b\}, \;
    \aA^\safe(x_R)=\{g,b\}.
\end{align*}

\paragraph{Choice of divergence.}
We consider the reverse Kullback--Leibler divergence
\begin{align*}
    d(\mu,q)=D_{\mathrm{KL}}(q\|\mu)
    =
    \sum_{a\in \aA} q(a)\log\frac{q(a)}{\mu(a)}.
\end{align*}

\paragraph{Optimal value function.}
Let $V^\star$ denote the optimal value function.

\medskip
\noindent
\emph{State $x_R$.}
Since both actions induce the same transition at $x_R$, no intervention is required, so $\tilde{\pol}^\star(x_R)=\pol(x_R)$.
The Bellman equation yields
\begin{align*}
    V^\star(x_R)
    =
    \gamma\left(\alpha V^\star(x_R)+(1-\alpha)V^\star(x_F)\right),
\end{align*}
and therefore
\begin{align}
\label{eq:VR}
    V^\star(x_R)
    =
    \frac{\gamma(1-\alpha)}{1-\gamma\alpha}\,V^\star(x_F).
\end{align}

\medskip
\noindent
\emph{State $x_N$.}
At $x_N$, only action $b$ is safe, hence
\begin{align*}
    \tilde{\pol}^\star(x_N)=\delta_b.
\end{align*}
The value is
\begin{equation}
\label{eq:VN}
\begin{split}
    V^\star(x_N)
    &=
    D_{\mathrm{KL}}(\delta_b\|\pol(x_N))
    +
    \gamma V^\star(x_R) \\
    &=
    -\log(1-r)+\gamma V^\star(x_R).
\end{split}
\end{equation}

\medskip
\noindent
\emph{State $x_F$.}
Let $q\in \Delta^\safe(x_F)$ with $q(g)=u$ and $q(b)=1-u$.
The Bellman objective becomes
\begin{align*}
    J(u)
    &=
    (1-u)\log\frac{1-u}{1-p}
    +
    u\log\frac{u}{p} \\
    &\quad
    +\gamma\left(u V^\star(x_N)+(1-u)V^\star(x_R)\right).
\end{align*}
Differentiating and setting the derivative to zero yields
\begin{align*}
    \log\frac{u(1-p)}{p(1-u)}
    =
    -\gamma\left(V^\star(x_N)-V^\star(x_R)\right).
\end{align*}
Solving gives
\begin{equation}
\label{eq:u-star}
\begin{gathered}
    u^\star
    =
    \frac{p\exp\left(-\gamma\Delta\right)}
    {1-p+p\exp\left(-\gamma\Delta\right)},
    \\
    \Delta\coloneqq V^\star(x_N)-V^\star(x_R).
\end{gathered}
\end{equation}

Substituting \eqref{eq:VN} shows that
\begin{align*}
    \Delta
    =
    -\log(1-r),
\end{align*}
so the continuation value $V^\star(x_R)$ cancels.
Hence,
\begin{align*}
    u^\star
    =
    \frac{p(1-r)^\gamma}{1-p+p(1-r)^\gamma}.
\end{align*}

Thus, the optimal shielded policy at $x_F$ is
\begin{align*}
    \tilde{\pol}^\star(x_F)(g)
    &=
    \frac{p(1-r)^\gamma}{1-p+p(1-r)^\gamma},\\
    \tilde{\pol}^\star(x_F)(b)
    &=
    \frac{1-p}{1-p+p(1-r)^\gamma}.
\end{align*}

\paragraph{Discussion: general trends.}
The only state where the shield is non-trivial is on $x_F$. In normal (i.e., unshielded) circumstances, the agent chooses to follow $g$ with probability $p$. The soft shield reduces this probability by multiplying it by a factor $\varphi(p,r,\gamma)\coloneqq \frac{(1-r)^\gamma}{1-p + p (1-r)^\gamma}$, with the following properties:

\begin{itemize}
    \item $\varphi(p,r,\gamma) \leq 1$. Since $(1-r)^\gamma \in [0,1]$, we have $
1-p+p(1-r)^\gamma - (1-r)^\gamma
= (1-p)\left(1-(1-r)^\gamma\right)\ge 0$, so $(1-r)^\gamma$ (the numerator) is less or equal than $1-p+p(1-r)^\gamma$ (the denominator).
\item Increasing in $p$, that is, the stronger the original policy is pushing towards action $g$ at $x_F$, the softer the shield.
\item Decreasing in $r$, that is, the stronger the original policy is pushing towards the unsafe action $g$ at $x_N$, the stronger the shield is pushing towards a safe action ($b$) in the previous state.
\item Decreasing in $\gamma$: the larger the weight of future costs (larger $\gamma$), the stronger  the shield pulls towards having a safe action $(b)$ now instead of in the following state.
\end{itemize}
The increasing/decreasing patterns come from the first derivatives. Let $D \coloneqq 1-p+p(1-r)^\gamma$, we have
\begin{align*}
\frac{\partial \varphi}{\partial p}
=
\frac{(1-r)^\gamma\left(1-(1-r)^\gamma\right)}{D^2}
\;\ge\; 0,
\end{align*}
\begin{align*}
\frac{\partial \varphi}{\partial r}
=
-\frac{(1-p)\gamma (1-r)^{\gamma-1}}{D^2}
\;\le\; 0,
\end{align*}
and
\begin{align*}
\frac{\partial \varphi}{\partial \gamma}
=
\frac{(1-p)(1-r)^\gamma \ln(1-r)}{D^2}
\;\le\; 0.
\end{align*}

\paragraph{Discussion: edge cases}
For the edge cases, we will consider what happens when one of the values is extreme (either 0 or 1), and the others are not.
\begin{itemize}
    \item If $p = 0$, that is, if the original agent is already maximally safe at $x_F$, the shield respects that decision fully.
Similarly,
if $r=0$, that is, the original agent is already maximally safe at $x_N$, $\varphi(p,r=0,\gamma) =1$, so the shield is transparent to the agent as well.
\item If $p=1$, that is, the original agent is maximally willing to follow to $x_N$, the shielded policy respects that with $\varphi(p=1, r,\gamma) = 1$. On the other hand, if $r=1$, i.e., the original agent would be maximally unsafe in $x_N$, the shield yields $\varphi(p,r=1,\gamma)=0$, so it fully prevents the agent from reaching $x_N$, as the cost in this state would be maximal.
\item If $\gamma=0$, that is only current costs are taken into account, the factor degenerates into $\varphi(p,r,\gamma=0)=1$, that is, the shield fully respects the agent's policy. This is because the shield prefers to pay no cost enforcing the current state, as enforcing subsequent states is free.
\item If $\gamma = 1$, so all costs along an execution count equally, then $\varphi(p,r,\gamma=1) = \frac{1-r}{1-rp}$.
\end{itemize}

\fi

\end{document}